\documentclass[manuscript]{acmart}
\usepackage{multirow}
\usepackage{subcaption}
\usepackage{enumitem}
\usepackage[most]{tcolorbox} 
\usepackage{colortbl}
\usepackage[linesnumbered,lined]{algorithm2e}
\usepackage{xcolor}
\usepackage{rotating}
\usepackage{makecell}       
\usepackage{tabularx}

\setlist[itemize]{leftmargin=*}

\AtBeginDocument{%
  }

\setcopyright{cc}
\setcctype{by}
\acmJournal{TSAS}
\acmYear{2026} \acmVolume{} \acmNumber{} \acmArticle{} \acmMonth{12} \acmPrice{}

\acmDOI{}
\acmISBN{}

\begin{document}

\title{Deterministic and Probabilistic Spatio-Temporal Interaction Order Prediction from Human Mobility}

\author{Jing Li}
\orcid{0000-0002-8913-1159}
\affiliation{%
  \institution{York University}
  \city{Toronto}
  \state{Ontario}
  \country{Canada}}
\email{jliellen@yorku.ca}

\author{Abed Matinpour}
\orcid{0009-0003-4634-6795}
\affiliation{%
  \institution{York University}
  \city{Toronto}
  \state{Ontario}
  \country{Canada}}
\email{abedma@yorku.ca}

\author{Manos Papagelis}
\orcid{0000-0003-0138-2541}
\affiliation{%
  \institution{York University}
  \city{Toronto}
  \state{Ontario}
  \country{Canada}}
\email{papaggel@eecs.yorku.ca}

\renewcommand{\shortauthors}{Li et al.}

\begin{abstract}
Forecasting future interactions among moving agents, namely who meets whom, where, when, for how long, and in what order, supports applications such as epidemic modeling, crowd management, and urban planning. Existing mobility forecasting methods primarily focus on individual trajectories, while temporal link prediction methods typically predict edges without reconstructing locations and durations. Moreover, human mobility is inherently uncertain, allowing multiple plausible interaction sequences to emerge from the same observations.
We study Spatio-Temporal Interaction Order Prediction (ST-IOP) in deterministic and probabilistic settings. For deterministic ST-IOP, we propose \textsc{InteractDiff}, an event-level discrete diffusion framework that forecasts future mobility through location transitions and dwell durations, deriving interactions and their temporal order from spatio-temporal overlap between predicted trajectories. For probabilistic ST-IOP, we introduce \textsc{InteractDiff++}, an inference-time extension that retains multiple reachability-constrained mobility paths per agent and samples joint mobility scenarios to estimate interaction-occurrence and conditional ordering probabilities without retraining.
Experiments on three simulated and two real-world datasets demonstrate the effectiveness of \textsc{InteractDiff} in trajectory forecasting, interaction prediction, and ordering. Compared with the strongest trajectory-based baselines, it improves trajectory accuracy by \textasciitilde30\%, interaction F1 by up to \textasciitilde40.5\% and Kendall's $\tau$ by \textasciitilde16\% on the simulated datasets, and achieves the best performance across these dimensions on both real-world datasets. Ablation and sensitivity analyses validate key model components and examine the effects of temporal and spatial configurations. Held-out-agent experiments demonstrate generalization.
Furthermore, \textsc{InteractDiff++} maintains comparable trajectory coverage while capturing alternative mobility futures, recovering \textasciitilde90\% of ground-truth interaction observations across sampled scenarios and estimating interaction-occurrence and conditional ordering probabilities.
\end{abstract}



\received{30 November 2026}
\maketitle

\section{Introduction}\label{sec:intro}

\begin{figure}[ht]
    \centering
    \includegraphics[width=1\columnwidth]{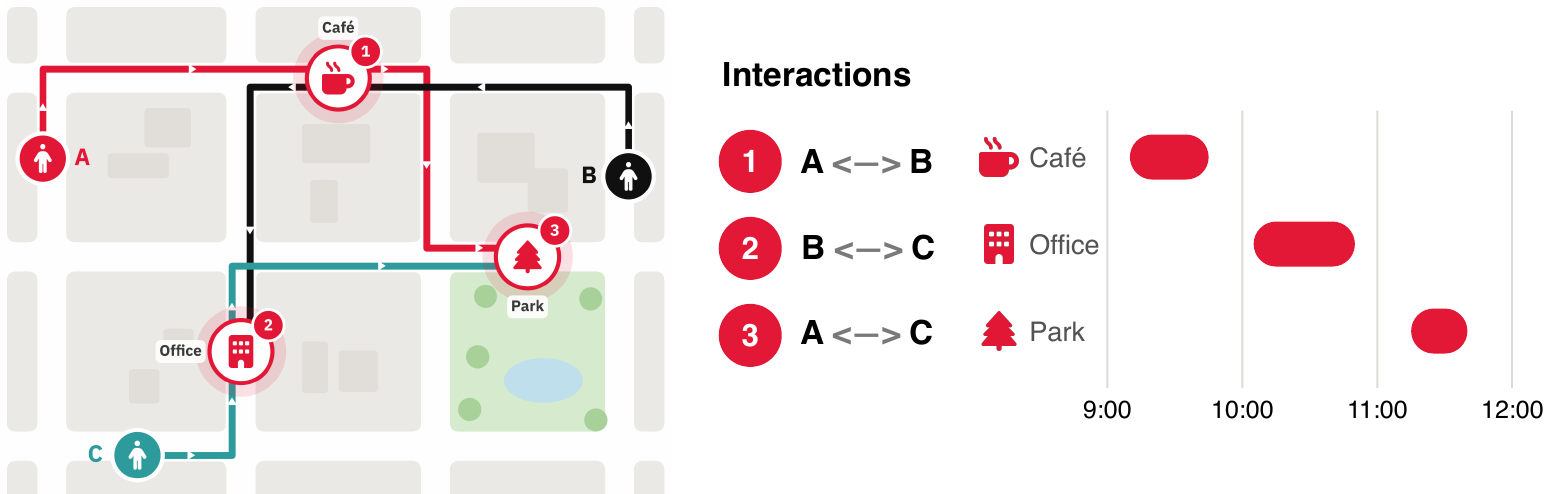}
    \caption{Illustration of spatio-temporal interaction order prediction (ST-IOP). Given historical mobility observations, the task predicts who interacts with whom, where and when interactions occur, how long they last, and their temporal order. In this example, Person A first meets Person B at the cafe (9:15--9:45), followed by an interaction between B and C at the office (10:05--10:50), and finally between A and C at the park (11:20--11:40).}
    \label{fig:motivation}
    \vspace{-8pt}
\end{figure}

\smallskip\noindent\textbf{Motivation \& The Problem of Interest.}
Advances in location-based services, mobile sensing, and social platforms have generated large volumes of human mobility data. These digital footprints, including \textit{geolocation traces} and \textit{point-of-interest (POI) check-ins}, provide opportunities to understand how people move and interact across urban spaces. In this paper, we study the \textsc{\underline{S}patio-\underline{T}emporal \underline{I}nteraction \underline{O}rder \underline{P}rediction} (ST-IOP) problem, which aims to predict future interactions among mobile agents, including \textit{who interacts with whom, where and when interactions occur, how long they last, and in what order}. Unlike conventional interaction prediction, ST-IOP considers both the spatial and temporal characteristics of encounters and their relative ordering, as illustrated in Figure~\ref{fig:motivation}.

\smallskip\noindent
The problem is motivated by applications where the sequence of interactions matters as much as their occurrence. For example, in epidemic modeling, the timing, duration, and order of potential contacts influence possible transmission pathways. In Figure~\ref{fig:motivation}, for instance, if A is infectious, B can pass the infection on to C at the office only because A meets B first. Reversing the order of these two interactions would break this transmission path. In transportation and crowd analytics, ordered interactions can reveal how individuals move through shared spaces, such as transportation hubs, workplaces, and public venues. In urban planning and location-based services, forecasting future co-occurrences can support resource allocation, demand management, and context-aware recommendations.

\smallskip\noindent
An additional challenge arises from the inherent uncertainty of human mobility. Given the same mobility history, an agent may follow multiple plausible future paths, differing in destinations, departure times, or dwell durations. These alternatives can produce different interactions and interaction orders. Consequently, a single predicted trajectory provides only one possible realization of future interactions and cannot adequately represent the uncertainty associated with their occurrence and relative ordering. This motivates extending deterministic ST-IOP forecasting to probabilistic ST-IOP.

\smallskip\noindent\textbf{The State of the Art \& Limitations.}
The work most closely related to ST-IOP is that of Xia et al.~\cite{xia2021forecasting}, which introduces \textit{interaction order prediction in temporal graphs}. However, their formulation does not explicitly account for the spatial characteristics of interactions and focuses on ordering interactions among a queried triplet of nodes. Other related research has studied \textit{trajectory prediction}~\cite{xu2022metaptp, yan2023precln, nadiri2025trajlearn} and \textit{next-POI prediction}~\cite{liu2016predicting, lian2020geography, liu2024nextlocllm}, which forecast future locations or mobility patterns from historical observations. ST-IOP is also related to \textit{temporal link prediction}~\cite{xu2020inductive, poursafaei2022towards, yu2023towards, wang2025dynamic, zou2025global}, which predicts future relationships or interactions between nodes in dynamic networks.

\smallskip\noindent
Although these approaches provide useful foundations, they address different aspects of future mobility and interactions. Trajectory forecasting does not directly determine which agents will interact or their relative interaction order, while temporal link prediction typically does not explicitly represent the locations and dwell durations of future encounters. Moreover, even when multiple future trajectories can be generated, translating these alternatives into interaction-occurrence and ordering probabilities requires reasoning about the joint mobility of multiple agents. Thus, existing formulations do not directly address the full ST-IOP task or its probabilistic extension.

\smallskip\noindent\textbf{Our Approach.}
To address these challenges, we propose \textsc{InteractDiff}, an event-level discrete diffusion framework for spatio-temporal interaction order prediction, together with \textsc{InteractDiff++}, a probabilistic inference extension.
Rather than predicting future interactions directly from historical interaction records, \textsc{InteractDiff} first forecasts the future mobility of individual agents. Given an agent's historical stay-event sequence, current location, elapsed dwell time, and temporal context, the model predicts the remaining dwell duration at the current location and generates future mobility events through discrete masked diffusion. Each event represents a location and its associated dwell duration. Temporal feature embeddings and causal self-attention capture temporal context and the sequential dependencies between mobility events. The generated events are subsequently expanded into time-indexed trajectories, from which future interactions are constructed by identifying spatio-temporal co-occurrences and ordering them according to their start times.

\smallskip\noindent
To account for multiple plausible futures, we further develop \textsc{InteractDiff++}, which extends the trained model with reachability-constrained multi-path inference without modifying its training objective. A spatial reachability constraint restricts candidate future locations based on observed movement distances, while multi-path decoding retains alternative mobility trajectories and assigns them relative confidence weights using their decoding traces. By sampling one retained trajectory per agent, \textsc{InteractDiff++} constructs multiple joint mobility scenarios, each producing a possible set of future interactions and interaction orders. Aggregating these scenarios enables the estimation of interaction-occurrence probabilities and conditional interaction-order probabilities, thereby extending ST-IOP from single-outcome forecasting to probabilistic ST-IOP prediction.

\smallskip\noindent\textbf{Contributions.}
The central idea of this work is to infer future interactions from event-level mobility forecasts while explicitly accounting for alternative mobility outcomes. By separating mobility generation from interaction construction, the proposed framework represents interactions with concrete spatial and temporal attributes and supports both deterministic and probabilistic predictions.
The main contributions of this paper are as follows:
\begin{itemize}[leftmargin=16pt]

    \item We formalize the \textsc{Spatio-Temporal Interaction Order Prediction} (ST-IOP) problem in deterministic and probabilistic settings, considering interaction participants, locations, timing, duration, and temporal order. We adopt a trajectory-based formulation in which interactions are derived from predicted spatio-temporal co-occurrences rather than extrapolated from historical interaction records. We further extend it to a probabilistic formulation that characterizes uncertainty in interaction occurrence and conditional ordering.

    \item We propose \textsc{InteractDiff}, an event-level discrete diffusion framework for deterministic ST-IOP. It decomposes future mobility into the remaining dwell time at the current location and subsequent location--dwell events, which are generated through masked diffusion with temporal feature embeddings and causal self-attention. Future interactions and their temporal order are then constructed from the expanded trajectories.

    \item We introduce \textsc{InteractDiff++}, a probabilistic inference extension that combines spatial reachability constraints, multi-path mobility decoding, and decoding-trace path confidence. By sampling joint mobility scenarios, it estimates interaction-occurrence and conditional ordering
    probabilities without retraining the underlying model.

    \item We conduct extensive experiments on three simulated and two real-world mobility datasets, comparing against baselines spanning trajectory forecasting, temporal point processes, trajectory diffusion models, and temporal link prediction. The results demonstrate the effectiveness of \textsc{InteractDiff} in trajectory forecasting, interaction prediction, and interaction ordering. We further investigate generalization to held-out
    agents, conduct ablation and sensitivity analyses, and evaluate the multi-path coverage and probabilistic prediction quality of \textsc{InteractDiff++}.

    \item To support reproducibility and further research on ST-IOP, we make our implementation publicly available.

    \vspace{-3pt}
    \begin{tcolorbox}[colback=black!5,colframe=black!70,
        boxrule=.5mm, boxsep=.2mm, top=1.0mm]
    \smallskip\noindent\textbf{GitHub repository:\\}
    \url{https://github.com/jliellen/InteractDiff}
    \end{tcolorbox}
    \vspace{-5pt}
\end{itemize}

\smallskip\noindent\textbf{Paper Organization.}
The remainder of the paper is organized as follows. Section~\ref{sec:problem} introduces the preliminaries and problem definition. Section~\ref{sec:method} presents the deterministic \textsc{InteractDiff} framework, followed by the probabilistic extension \textsc{InteractDiff++} in Section~\ref{sec:InteractDiff++}. Section~\ref{sec:experiments} reports the experimental evaluation. Section~\ref{sec:related} reviews related work, and Section~\ref{sec:ethics} provides the ethical implications. Section~\ref{sec:conclusion} concludes the paper.

\section{Preliminaries and Problem Definition}
\label{sec:problem}
In this section, we introduce the preliminaries relevant to our framework and formally define the spatio-temporal interaction order prediction problem and its probabilistic extension. Table~\ref{tab:notations} summarizes the main notations used in this work.

\subsection{Preliminaries}
\label{sec:preliminaries}

\smallskip\noindent\textbf{Definition 2.1 (Trajectory).}
Let $\mathcal{U}=\{u_1,u_2,\ldots,u_N\}$ denote a set of $N$ moving agents. Time is discretized into equal-length intervals, and the locations of agents are recorded at discrete time steps. Let $l_u^t$ denote the geolocation of agent $u$ at time step $t$. A trajectory of agent $u$ over the period $[1,t]$ is represented as $(l_u^1,l_u^2,\ldots,l_u^t)$.

\smallskip\noindent\textbf{Definition 2.2 (Cell-based Trajectory).}
Let $\mathcal{C}=\{c_1,c_2,\ldots,c_M\}$ denote a discrete spatial partition of the study region. The partition can be instantiated using grid cells, road-network regions, H3 cells, or other discrete spatial units. Each geolocation is mapped to its corresponding spatial cell. We use $c_u^t\in\mathcal{C}$ to denote the cell occupied by agent $u$ at time step $t$. The historical cell-based trajectory of agent $u$ is therefore represented as $X_u^{1:t}=(c_u^1,c_u^2,\ldots,c_u^t)$. In this work, we employ a quadtree-based
spatial partition.

\smallskip\noindent\textbf{Definition 2.3 (Stay Event).}
Human trajectories often contain long consecutive repetitions of the same location or spatial cell, reflecting daily mobility patterns~\cite{amiri2024pol}. A cell-based trajectory can therefore be compressed into a sequence of stay events by merging consecutive identical cells. Each stay event is represented by a cell and its dwell duration. For example, the cell-based trajectory $(c_a,c_a,c_a,c_b,c_b)$ can be represented as $[(c_a,3),(c_b,2)]$, indicating that the agent remains in cell $c_a$ for three time steps and then in cell $c_b$ for two time steps.

\smallskip\noindent\textbf{Definition 2.4 (Mobility Event).}
Building on the stay-event representation, a mobility event is formally defined as a maximal consecutive segment during which an agent remains in the same spatial cell. For agent $u$, the $i$-th mobility event is represented as $e_u^i=(c_u^i,d_u^i,s_u^i,q_u^i)$, where $c_u^i\in\mathcal{C}$ is the staying cell, $d_u^i$ is the dwell duration, and $s_u^i$ and $q_u^i$ denote the start and end time steps, respectively. Specifically, $d_u^i=q_u^i-s_u^i+1$. The resulting mobility-event sequence of agent $u$ is denoted by $E_u=(e_u^1,e_u^2,\ldots)$. At prediction time $t$, $E_u^{<t}$ denotes the historical completed mobility events available before the current event.

\begin{figure*}[t]
    \centering
    \includegraphics[width=0.98\textwidth]{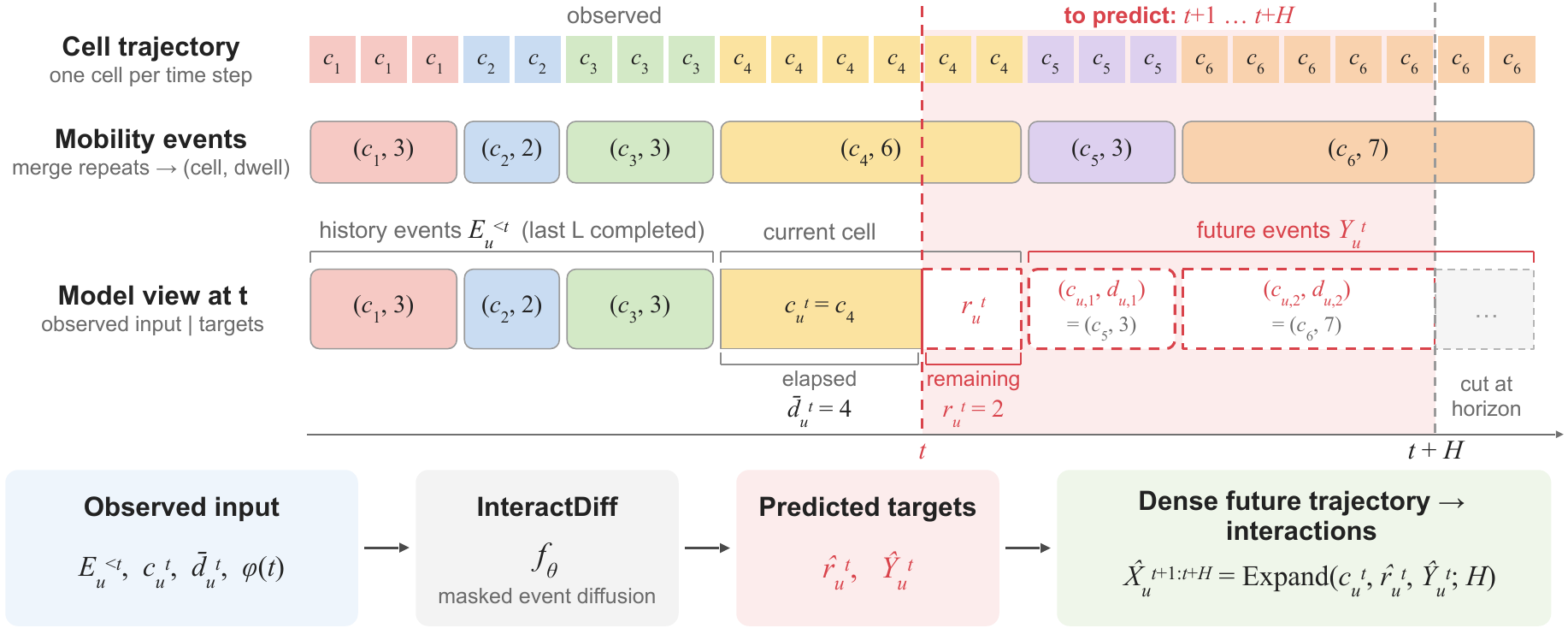}
     \caption{Illustration of event-level mobility forecasting. Consecutive observations in the same cell are aggregated into mobility events. Given the completed event history and the current ongoing event, \textsc{InteractDiff} predicts the remaining dwell time and future location--dwell events, which are expanded into a dense trajectory over the prediction horizon.}
    \label{fig:prediction_process}
\end{figure*}

\smallskip\noindent\textbf{Definition 2.5 (Future Mobility Event).}
At a prediction anchor time $t$, agent $u$ is located in the current cell $c_u^t$. Let $\bar{d}_u^t$ denote the elapsed dwell time in its current mobility event, and $r_u^t$ the remaining dwell time, i.e., the number of future time steps the agent will continue to stay in its current cell before moving to another cell.
We decompose future mobility into two parts: (i) the remaining current dwell time $r_u^t$; and (ii) a sequence of future mobility events following departure from the current cell. The latter is denoted by
\[ Y_u^t=
    \left((c_{u,1},d_{u,1}), (c_{u,2},d_{u,2}), \ldots,     (c_{u,K_u},d_{u,K_u})
    \right),
\]
where $c_{u,k}$ and $d_{u,k}$ denote the destination cell and dwell duration of the $k$-th future event, respectively, and $K_u$ is the number of future events.
Combining the remaining current dwell time and the future event sequence, the dense future trajectory is reconstructed as
\[
    X_u^{t+1:t+H}
    =   \operatorname{Expand} \left(c_u^t,r_u^t,Y_u^t;H\right),
\]
where $\operatorname{Expand}(\cdot)$ repeats each cell according to its dwell duration until the reconstructed trajectory reaches the prediction horizon $H$. Specifically, the current cell $c_u^t$ is repeated for $r_u^t$ future time steps, followed by the destination cells in $Y_u^t$ according to their respective dwell durations. Figure~\ref{fig:prediction_process} illustrates the event-level mobility forecasting formulation. At prediction time $t$, the model observes the completed historical events, the current cell, and its elapsed dwell time. It predicts the remaining dwell time and subsequent mobility events, which are expanded into a dense future trajectory over the prediction horizon $H$.

\smallskip\noindent\textbf{Definition 2.6 (Spatio-Temporal Interactions: \textsc{Strong} and \textsc{Weak}).} We define a spatio-temporal interaction as the spatial co-occurrence of two agents. Given agents $u$ and $v$, an interaction is represented as $I=(u,v,c,t_s,t_e)$, where $c$ is the interaction location, and $t_s$ and $t_e$ are its start and end time steps, respectively.
A \textsc{strong} interaction occurs when two agents occupy the same spatial cell for at least $\delta$ overlapping time steps. Formally, the agents satisfy $c_u^t=c_v^t$ throughout the interaction interval, with $t_e-t_s+1\geq\delta$.
A \textsc{weak} interaction adopts a relaxed spatial condition. Let $\pi(\cdot)$ be a spatial relaxation function that maps a fine-grained cell to a coarser region, parent cell, or neighborhood. A \textsc{weak} interaction occurs when $\pi(c_u^t)=\pi(c_v^t)$ and $c_u^t\neq c_v^t$ for at least $\delta$ overlapping time steps. Thus, \textsc{strong} interactions capture exact cell-level co-location, whereas \textsc{weak} interactions capture approximate spatial proximity.

\smallskip\noindent 
Consecutive observations satisfying the same interaction condition are grouped into a continuous interaction. Separated occurrences are treated as distinct interactions, even when they involve the same agents and locations. The underlying cell-based trajectories retain the individual agents' locations at each time step, which are used for location-aware interaction evaluation.
For a prediction window $[t+1,t+H]$, the ground-truth future interaction set is denoted as
\[
    \mathcal{I}_{t+1:t+H}
    =
    \{I_1,I_2,\ldots,I_{|\mathcal{I}|}\}.
\]
Since each interaction has a start time, the interactions naturally form a temporal sequence. For any two interactions $I_i$ and $I_j$, we define $I_i\prec I_j$ if $t_s(I_i)<t_s(I_j)$. Interactions with identical start times are ordered using a deterministic tie-breaking rule based on agent identifiers.

\subsection{Problem Definition}

\smallskip\noindent\textbf{Problem 1 (Spatio-Temporal Interaction Order Prediction).}
Given the historical trajectories of $N$ agents up to anchor time $t$,
\[
    \mathcal{X}^{1:t}
    =
    \left\{
    X_u^{1:t}\mid u\in\mathcal{U}
    \right\},
\]
and a future prediction horizon $H$, the goal is to predict an ordered
future interaction sequence
\[
    \hat{\mathcal{I}}_{t+1:t+H}
    =
    [\hat I_1,\hat I_2,\ldots,\hat I_{\hat M}],
\]
where each predicted interaction $\hat I_m$ contains an agent pair, an interaction location, and the predicted interaction start and end times. The predictions should match the ground-truth future interactions in terms of participating agents, spatial locations, temporal overlap, and relative temporal order.

\smallskip\noindent
In this work, we solve ST-IOP using a trajectory-based generative approach. Specifically, for each agent $u$, we first predict the remaining current dwell time and the future event sequence:
\[
    (\hat r_u^t,\hat Y_u^t)
    =
    f_\theta
    \left(
    E_u^{<t},c_u^t,\bar d_u^t,t
    \right),
\]
where $E_u^{<t}$ represents historical mobility events, $c_u^t$ is the current location, $\bar d_u^t$ is the elapsed current dwell time, and $t$ provides temporal context. The predicted future trajectory is
then reconstructed as
\[
    \hat X_u^{t+1:t+H}
    =
    \operatorname{Expand}
    \left(
    c_u^t,\hat r_u^t,\hat Y_u^t;H
    \right).
\]
Finally, predicted interactions among all agents are constructed by applying the interaction operator:
\[
    \hat{\mathcal{I}}_{t+1:t+H}
    =
    \operatorname{Interact}
    \left(
    \left\{
    \hat X_u^{t+1:t+H}
    \mid u\in\mathcal{U}
    \right\}
    \right).
\]
Here, $\operatorname{Interact}(\cdot)$ identifies agent pairs satisfying the spatial and temporal interaction criteria in Definition~2.6 and orders the resulting interactions according to their predicted start times.

\smallskip\noindent\textbf{Problem 2 (Probabilistic ST-IOP).}
A single predicted trajectory represents only one possible future mobility outcome. However, multiple future trajectories may be plausible given the same history, and these alternatives can lead to different interactions and interaction orders. We therefore extend the deterministic ST-IOP formulation to probabilistic prediction.

\smallskip\noindent
Instead of producing only one future trajectory per agent, the probabilistic extension retains up to $\Xi$ alternative mobility paths, each associated with a normalized confidence weight. By sampling one retained path per agent, the model constructs $R$ joint mobility scenarios, each representing a possible realization of future interactions.
The objective is to estimate two types of probabilities from these scenarios: (i) interaction-occurrence probabilities, which describe how frequently a spatio-temporal interaction occurs at a particular future time step; and (ii) interaction-order probabilities, which describe the relative order of two distinct continuous interactions, conditional on their joint occurrence. The probabilistic inference procedure is presented in Section~\ref{sec:InteractDiff++}.

\smallskip\noindent
Unlike conventional next-location or trajectory prediction, ST-IOP focuses on the interactions arising from the joint mobility of multiple agents. It also differs from temporal link prediction because interactions are grounded in explicit spatial locations, temporal overlap, and dwell durations. The probabilistic extension further accounts for multiple plausible interaction outcomes rather than relying on a single deterministic forecast.

\begin{table*}[!t]
\centering
\small
\setlength{\tabcolsep}{4pt}
\renewcommand{\arraystretch}{1.0}
\caption{Summary of main notations.}
\label{tab:notations}
\renewcommand{\arraystretch}{1.12}
\begin{tabular*}{\textwidth}{@{\extracolsep{\fill}}ll}
\toprule
\textbf{Notation} & \textbf{Description} \\
\midrule

$\mathcal{U}$ &
Set of moving agents; $u,v\in\mathcal{U}$,
$N=|\mathcal{U}|$. \\

$t$ &
Discrete time step and prediction anchor time. \\

$H$ &
Future prediction horizon in discrete time steps. \\

$\mathcal{C}=\{c_1,\ldots,c_M\}$ &
Discrete spatial vocabulary of quadtree leaf cells. \\

$c_u^t$ &
Cell occupied by agent $u$ at time step $t$. \\

$X_u^{1:t}$, $X_u^{t+1:t+H}$ &
Historical and future cell-based trajectories. \\

$e_u^i=(c_u^i,d_u^i,s_u^i,q_u^i)$ &
$i$-th mobility event: cell, dwell duration,
start time, and end time. \\

$E_u$ &
Mobility-event sequence of agent $u$. \\

$E_u^{<t}$ &
Historical completed mobility events
used as input at anchor time $t$. \\

$L$ &
Number of historical mobility events
in the lookback window. \\

$\bar{d}_u^t$ &
Elapsed dwell time in the current cell. \\

$r_u^t$, $\hat r_u^t$ &
Ground-truth and predicted remaining dwell time. \\

$Y_u^t$, $\hat Y_u^t$ &
Ground-truth and predicted future event sequences. \\

$K$ &
Maximum number of future event slots
in the diffusion model. \\

$\mathcal{K}_u^t$ &
Set of valid future event slots for agent $u$. \\

$I=(u,v,c,t_s,t_e)$ &
Spatio-temporal interaction between agents
$u$ and $v$ at location $c$,
from time $t_s$ to $t_e$. \\

$\mathcal{I}_{t+1:t+H}$ &
Ground-truth future interaction set. \\

$\hat{\mathcal{I}}_{t+1:t+H}$ &
Predicted ordered future interaction sequence. \\

$\delta$ &
Minimum temporal overlap required
to define an interaction. \\

$\pi(\cdot)$ &
Spatial relaxation function for
\textsc{weak} interactions. \\

$I_i\prec I_j$ &
Interaction $I_i$ precedes $I_j$
according to their start times. \\

$\mathcal{Q}$ &
Quadtree for adaptive spatial discretization. \\

$B(q)$ &
Spatial region represented by quadtree node $q$;
$B(c)$ denotes a leaf-cell region. \\

$\Omega$ &
Spatial domain covered by the quadtree. \\

$D$ &
Maximum quadtree depth. \\

$\beta$ &
Maximum quadtree leaf-cell capacity. \\

$\theta$ &
Learnable parameters of the diffusion model. \\

$\mathbf{h}_u^t$ &
Encoded historical mobility representation
of agent $u$. \\

$n$ &
Discrete diffusion/denoising step. \\

$\tilde{Y}_{u,n}^t$ &
Corrupted future-event sequence
at diffusion step $n$. \\

$d_{\min}(c_i,c_j)$ &
Minimum spatial distance between two cell regions. \\

$\alpha$ &
Quantile used to estimate the reachability
threshold from training displacements. \\

$\eta$ &
Reachability distance threshold. \\

$\mathcal{R}(c)$ &
Set of destination cells reachable
from cell $c$. \\

$\Xi$, $\Xi_{u,t}$ &
Maximum and actual numbers of retained
future paths for agent $u$ at anchor time $t$. \\

$\xi$ &
Index of a retained future mobility path. \\

$\mathcal{T}_u^t$ &
Set of retained future paths for agent $u$. \\

$\hat{T}_{u,\xi}^t$ &
$\xi$-th retained future mobility path
of agent $u$ at anchor time $t$. \\

$\omega_{u,\xi}^t$ &
Normalized decoding-trace confidence
weight of path $\hat{T}_{u,\xi}^t$. \\

$R$ &
Number of sampled joint mobility scenarios. \\

$\mathcal{S}_m$ &
$m$-th sampled joint mobility scenario. \\

$\mathcal{I}_w^{(m)}$ &
Interactions constructed from scenario $m$
in prediction window $w$. \\

\bottomrule
\end{tabular*}
\end{table*}

\section{The \textsc{Interactdiff} Model: Deterministic ST-IOP}
\label{sec:method}
This section presents \textsc{InteractDiff}, our event-level diffusion framework for deterministic ST-IOP. We first describe the preprocessing procedure that transforms raw trajectories into mobility-event sequences in Section~\ref{subsec:event_construction}. Then we introduce the event-level forecasting model in Section~\ref{subsec:trajectory_grounded_event_diffusion}, its training objective in Section~\ref{subsec:training_objective}, and the construction of future interactions from predicted trajectories in Section~\ref{subsec:Interaction_construction}. Finally, in Section~\ref{subsec:computational_complexity} we analyze its computational complexity. The probabilistic inference extension, \textsc{InteractDiff++}, is presented separately in Section~\ref{sec:InteractDiff++}.

\subsection{Overview}
\label{subsec:method_overview}

\begin{figure*}[t]
    \centering
    \includegraphics[width=0.98\textwidth]{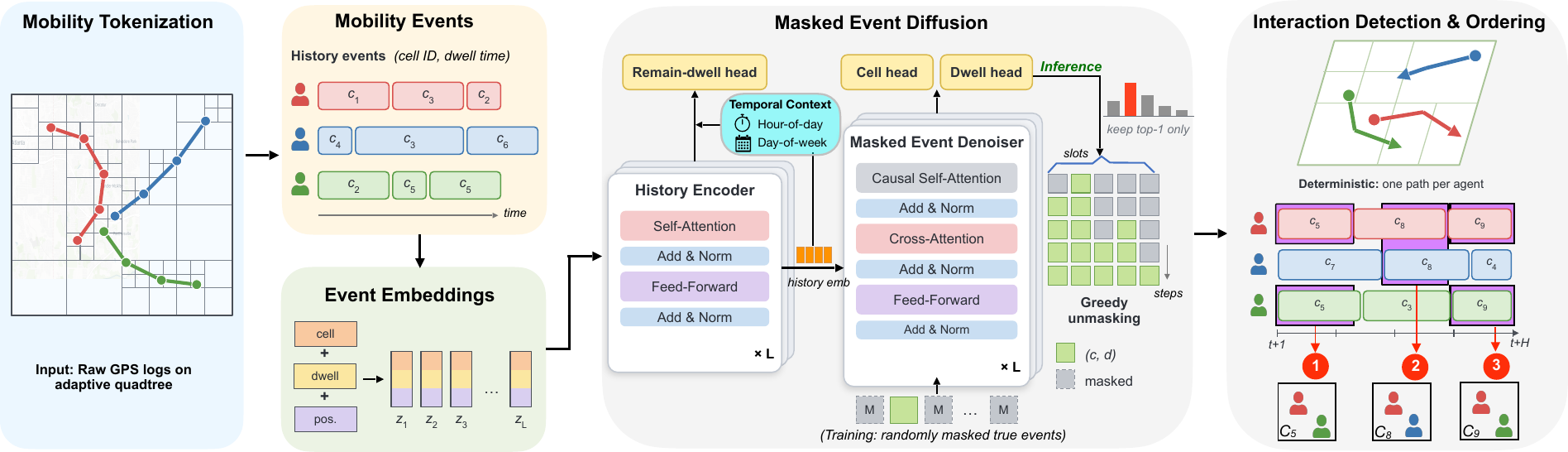}
     \caption{Overview of the \textsc{InteractDiff} architecture. Historical trajectories are mapped to quadtree cells, converted into mobility events characterized by cells and dwell duration, and then encoded to capture spatio-temporal mobility patterns. An event-level masked diffusion model then predicts future locations and dwell durations, from which future interactions and their temporal order are derived via spatio-temporal overlap.}
    \label{fig:InteractDiff_architecture}
\end{figure*}

We propose \textsc{InteractDiff}, a trajectory-based framework that first forecasts each agent's future mobility and then derives interactions from predicted spatio-temporal overlap. This design preserves the location, timing, and duration information required to predict future interactions and their relative order.
Figure~\ref{fig:InteractDiff_architecture} illustrates the overall pipeline. Raw trajectories are first mapped to quadtree cells and compressed into mobility events, each representing a visited cell and its dwell duration. At prediction anchor time $t$, the model observes historical mobility events, the current cell, elapsed dwell time, and temporal context. It then predicts the remaining dwell time in the current cell and generates future mobility events through discrete masked diffusion. The predicted events are expanded into dense cell-based trajectories, from which future interactions are constructed using explicit spatio-temporal overlap and ordered by their start times.

\subsection{Preprocessing and Event Construction}
\label{subsec:event_construction}

\subsubsection{Quadtree-Based Spatial Discretization of Trajectories}

Let $\mathcal{P}=\{p_i=(\lambda_i,\phi_i,t_i,u_i)\}_{i=1}^{|\mathcal{P}|}$ denote a collection of trajectory records, where $(\lambda_i,\phi_i)$ is the longitude--latitude coordinate of point $p_i$, $t_i$ is its timestamp, and $u_i$ is the corresponding agent. We discretize the spatial observations using a quadtree $\mathcal{Q}$, which recursively partitions the spatial domain $\Omega\subset\mathbb{R}^2$ into axis-aligned cells. Each quadtree node $q\in\mathcal{Q}$ corresponds to a spatial region $B(q)\subseteq\Omega$. Starting from the root cell covering $\Omega$, a cell is recursively divided into four equal subcells whenever the number of trajectory points assigned to it exceeds a maximum bucket capacity $\beta$, provided that its depth remains below a predefined maximum depth $D$. The resulting leaf nodes define an adaptive spatial partition $\mathcal{C}=\{c_1,c_2,\ldots,c_M\}$, where spatially dense regions are represented by smaller cells and sparse regions by larger cells. Each trajectory point $p_i$ is assigned to the unique leaf cell $c(p_i)\in\mathcal{C}$ that contains its coordinate, thereby transforming each raw trajectory into a discrete sequence of quadtree cell identifiers. This discretization provides a common spatial vocabulary for all agents and enables interactions to be defined through cell-level spatial relationships. Compared with a uniform grid, the quadtree adapts its resolution to the spatial density of the data, avoiding excessive empty cells in sparse regions while preserving fine-grained spatial resolution in frequently visited areas. 

\subsubsection{Mobility Event Construction} 
Dense cell-based trajectories often contain long consecutive repetitions of the same cell. To reduce this redundancy, we compress each trajectory into a sequence of mobility events:
\[
    E_u=(e_u^1,e_u^2,\ldots,e_u^{J_u}),
\]
where each event $e_u^j=(c_u^j,d_u^j,s_u^j,q_u^j)$ is defined in Definition~2.4. For event-level modeling, we represent each event using its cell and dwell-duration components $(c_u^j,d_u^j)$. Its start and end times are retained for temporal alignment and anchor-time sample construction.

\smallskip\noindent\textbf{Anchor-Time Sample Construction.}
For each prediction anchor time $t$, the model observes historical mobility information up to $t$ and predicts the following $H$ time steps. Let $j(t)$ index the mobility event containing the anchor time. The elapsed dwell time is
\[
    \bar d_u^t=t-s_u^{j(t)}+1,
    \]
    and the remaining dwell time is
    \[
    r_u^t=q_u^{j(t)}-t.
\]
Thus, $r_u^t$ measures the number of future time steps for which agent $u$ remains in its current cell after the anchor time.

\smallskip\noindent\textbf{Future Event Targets.}
The target future mobility is decomposed into the remaining current dwell time $r_u^t$ and the future departure-event sequence $Y_u^t$. This decomposition avoids repeatedly predicting the current cell and allows the event generator to focus on subsequent location transitions and dwell durations. Given these targets, the dense future trajectory is reconstructed as
\[
    X_u^{t+1:t+H}
    =
    \operatorname{Expand}
    \left(c_u^t,r_u^t,Y_u^t;H\right).
\]
The expansion first repeats the current cell for $r_u^t$ future time steps and then expands the subsequent events according to their dwell durations, truncating the resulting sequence at horizon $H$.

\subsection{Trajectory-based Event Diffusion Model}
\label{subsec:trajectory_grounded_event_diffusion}

\subsubsection{Trajectory-based Forecasting}
\textsc{InteractDiff} predicts future interactions through the forecast mobility of individual agents. For agent $u$ at anchor time $t$, the model predicts the remaining dwell time and future departure events:
\[
    (\hat r_u^t,\hat Y_u^t)
    =
    f_\theta\left(
    E_u^{<t},c_u^t,\bar d_u^t,\phi(t)
    \right),
\]
where
\[
    E_u^{<t}
    =
    (e_u^{j-L+1},\ldots,e_u^j)
\]
contains the most recent $L$ completed mobility events before the anchor, $c_u^t$ is the current cell, $\bar d_u^t$ is the elapsed dwell time, and $\phi(t)$ represents temporal context. Here, $j$ indexes the last completed event before the current ongoing event.
The predicted remaining dwell time determines how long the agent continues occupying its current cell, while $\hat Y_u^t$ specifies subsequent visited cells and their dwell durations. Together, they provide a compact representation of future mobility that can be expanded into a dense trajectory. Interactions are then derived from the predicted trajectories rather than directly generated as temporal edges.

\subsubsection{Mobility Event Representation Learning}
\smallskip\noindent\textbf{Input Representation}. 
Each historical event is represented by its cell and dwell duration. For the $i$-th historical event, we construct an event embedding as follows:
\begin{equation*}
    \mathbf{z}_{u,i}
    = \mathbf{e}_c(c_{u,i}) + \mathbf{e}_d(d_{u,i}) + \mathbf{e}_p(i),
\end{equation*}
where $\mathbf{e}_c(\cdot)$ is a cell embedding, $\mathbf{e}_d(\cdot)$ is a dwell-duration embedding, and $\mathbf{e}_p(\cdot)$ is a positional embedding. The current state is encoded separately using the current cell and elapsed dwell time:
\begin{equation*}
    \mathbf{s}_u^t =  \mathbf{e}_c(c_u^t)
    +  \mathbf{e}_{\bar{d}}(\bar{d}_u^t)
    +  \mathbf{e}_{time}(\phi(t)).
\end{equation*}
Here, $\mathbf{e}_{time}(\phi(t))$ represents the embedded temporal feature used by the model. Specifically, for each anchor time $t$, we encode its temporal context using time-of-day and day-of-week embeddings. The time-of-day index is discretized into $288$ bins, corresponding to $5$-minute intervals within a day, and the day-of-week index is discretized into $7$ bins. These temporal embeddings are added to the current-state representation:
\begin{equation*}
    \mathbf{e}_{time}(\phi(t))
    =
    \mathbf{e}_{tod}(tod(t))
    +
    \mathbf{e}_{dow}(dow(t)),
\end{equation*}
where $tod(t)$ and $dow(t)$ denote the time-of-day and day-of-week indices of the anchor time.

\smallskip\noindent\textbf{History Encoding.}
The historical event embeddings are passed to an event encoder:
\begin{equation*}
    \mathbf{H}_u^t
    =
    \mathrm{Enc}_\theta
    \left(
    \mathbf{z}_{u,1},
    \mathbf{z}_{u,2},
    \ldots,
    \mathbf{z}_{u,L}
    \right),
\end{equation*}
where $\mathbf{H}_u^t \in \mathbb{R}^{L \times D}$ contains the contextualized historical event representations. We then obtain a history representation by mean pooling:
\begin{equation*}
    \mathbf{h}_u^t
    =\mathrm{Mean}
    \left(
    \mathbf{H}_u^t
    \right).
\end{equation*}

\smallskip\noindent
The pooled vector $\mathbf{h}_u^t$ serves as a global summary of the agent's recent mobility history. It is used to condition both the remaining-dwell prediction head and the future-event denoising module. In the denoising module, a projected version of $\mathbf{h}_u^t$ is added to each future event slot, allowing all generated future events to depend on the agent's recent movement pattern.

\smallskip\noindent\textbf{Remaining-dwell Prediction.}
Before generating future departure events, the model predicts how long the agent will remain in the current cell after the anchor time. The remaining-dwell distribution is computed as
\begin{equation*}
    p_\theta \left( r_u^t \mid E_u^{<t}, c_u^t, \bar{d}_u^t, \phi(t) \right)
    = \mathrm{Softmax}
    \left( g_r
    \left(
    [\mathbf{h}_u^t ; \mathbf{s}_u^t]
    \right)
    \right),
\end{equation*}
where $g_r(\cdot)$ is a prediction head and $[\cdot ; \cdot]$ denotes concatenation. Separating remaining-dwell prediction from future departure-event generation avoids forcing the event generator to repeatedly output the current cell.

\subsubsection{Event-level Discrete Diffusion}

The future target $Y_u^t$ consists of $K$ event slots. Each slot contains a future cell and a dwell duration. We model this sequence using a discrete denoising process over event tokens. During training, a diffusion step $n$ is sampled, and part of the future event sequence is corrupted by replacing selected cell and dwell-duration tokens with mask tokens. Let $\tilde{Y}_{u,n}^t$ denote the corrupted future event sequence at diffusion step $n$. The denoising model predicts the clean future event sequence conditioned on the corrupted sequence and the historical context:
\begin{equation*}
    p_\theta
    \left(
    Y_u^t
    \mid
    \tilde{Y}_{u,n}^t,
    n,
    \mathbf{h}_u^t,
    \mathbf{s}_u^t
    \right).
\end{equation*}

\smallskip\noindent 
For each future event slot $k$, the denoising network predicts categorical distributions over its destination cell and dwell duration:
\begin{align*}
    &p_\theta\left(
    c_{u,k}\mid
    \tilde Y_{u,n}^t,n,
    \mathbf h_u^t,\mathbf s_u^t
    \right),\\
    &p_\theta\left(
    d_{u,k}\mid
    \tilde Y_{u,n}^t,n,
    \mathbf h_u^t,\mathbf s_u^t
    \right).
\end{align*}
The cell distribution specifies the predicted destination, while the dwell-duration distribution determines how long the agent remains there. During iterative denoising, corrupted future event tokens are progressively reconstructed under the historical and current-state context.

\smallskip\noindent\textbf{Causal Self-Attention.}
Since future stay events are temporally ordered, we apply a causal self-attention mask over future event slots in the denoising module. For a future event position $i$, the representation can attend to historical context and earlier future positions, but not to later future positions. For future event positions $i$ and $j$, the mask is defined as
\begin{equation*}
    M_{ij}
    =
    \begin{cases}
    0, & j \leq i, \\
    -\infty, & j > i.
    \end{cases}
\end{equation*}
The masked attention is computed as
\begin{equation*}
    \mathrm{Attn}
    \left(
    \mathbf{Q},
    \mathbf{K},
    \mathbf{V}
    \right)
    =
    \mathrm{Softmax}
    \left(
    \frac{\mathbf{Q}\mathbf{K}^{\top}}{\sqrt{D}}
    +
    M
    \right)
    \mathbf{V}.
\end{equation*}
This mask prevents earlier future event slots from directly attending to later slots while allowing each slot to incorporate preceding future events and the encoded historical context. Hence, it introduces a sequential inductive bias into the denoising process.

\subsection{Training objective}
\label{subsec:training_objective}

The model is trained to predict the remaining current dwell time and reconstruct future departure events from their corrupted tokens. At each training iteration, a diffusion step $n$ is sampled, producing a corrupted event sequence $\tilde Y_{u,n}^t$. The cell prediction loss is
\[
    \mathcal L_{cell}
    =
    -\sum_{k\in\mathcal K_u^t}
    \log p_\theta\left(
    c_{u,k}\mid
    \tilde Y_{u,n}^t,n,
    \mathbf h_u^t,\mathbf s_u^t
    \right),
\]
where $\mathcal K_u^t$ denotes the valid future event slots.
The dwell-duration prediction loss is
\[
    \mathcal L_{dwell}
    =
    -\sum_{k\in\mathcal K_u^t}
    \log p_\theta\left(
    d_{u,k}\mid
    \tilde Y_{u,n}^t,n,
    \mathbf h_u^t,\mathbf s_u^t
    \right).
\]
The remaining-dwell prediction loss is
\[
    \mathcal L_{remain}
    =
    -\log p_\theta\left(
    r_u^t\mid
    \mathbf h_u^t,\mathbf s_u^t
    \right).
\]
The overall training objective is
\[
    \mathcal L
    =
    \mathcal L_{cell}
    +
    \lambda_d\mathcal L_{dwell}
    +
    \lambda_r\mathcal L_{remain},
\]
where $\lambda_d$ and $\lambda_r$ control the relative contributions of dwell-duration and remaining-dwell prediction.
The same trained model is used by \textsc{InteractDiff++}. Its probabilistic inference procedure does not introduce additional training objectives.

\subsection{From Predicted Events to Interactions}
\label{subsec:Interaction_construction}
Given the predicted remaining dwell time $\hat r_u^t$ and future event sequence $\hat Y_u^t$, we reconstruct each agent's future cell-based trajectory using $\operatorname{Expand}(\cdot)$.
Future interactions are then constructed using the same spatial and temporal criteria defined in Section~\ref{sec:problem}. For each agent pair, an interaction is identified when their predicted trajectories satisfy the corresponding spatial condition for at least $\delta$ overlapping time steps. The resulting predictions are
\[
    \hat{\mathcal I}_{t+1:t+H}
    =
    \operatorname{Interact}
    \left(
    \left\{
    \hat X_u^{t+1:t+H}
    \mid u\in\mathcal U
    \right\}
    \right).
\]
Each predicted interaction contains the participating agents, interaction location, and start and end times. The interactions are ordered by their predicted start times, producing the final ST-IOP prediction.

\subsection{Computational Complexity}
\label{subsec:computational_complexity}

The computational cost of \textsc{InteractDiff} consists of mobility forecasting and interaction construction. Let $L$ denote the history length, $K$ the number of future event slots, $S$ the number of denoising steps, $d$ the hidden dimension, and $\ell$ the number of Transformer layers.
For each agent-anchor sample, history self-attention requires $O(\ell L^2d)$ operations, while future-event self-attention across $S$ denoising steps requires $O(S\ell K^2d)$. With dense categorical prediction over $M$ spatial cells, output vocabulary scoring additionally requires $O(SKMd)$ operations. 
After forecasting the $N$ agents, reconstructing their dense trajectories takes $O(NH)$ time. Interaction construction requires $O(N^2H)$ operations over horizon $H$, although spatial indexing can reduce the number of candidate agent pairs examined at each time step.

\section{The \textsc{InteractDiff++} Model: Probabilistic ST-IOP}
\label{sec:InteractDiff++}
The original \textsc{InteractDiff} decoder produces one future trajectory per agent. However, multiple mobility futures may be plausible from the same history, and these alternatives can lead to different interactions and interaction orders. We therefore extend \textsc{InteractDiff} with an inference-time procedure, \textsc{InteractDiff++}, that retains multiple future trajectories and propagates their uncertainty to interaction prediction. The trained model and its training objective remain unchanged.

\subsection{Overview}
\begin{figure*}[t]
    \centering
    \includegraphics[width=1\textwidth]{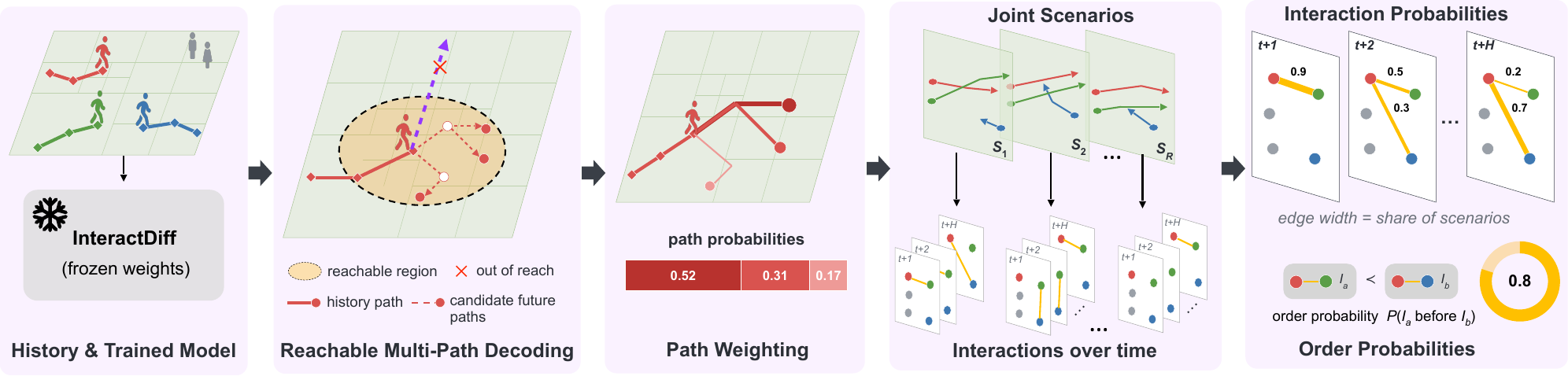}
    \caption{Overview of the \textsc{InteractDiff++} pipeline. The frozen trained \textsc{InteractDiff} model generates multiple reachability-constrained future paths for each agent without retraining. Decoder-derived confidence weights guide the sampling of joint mobility scenarios, from which interaction-occurrence probabilities and conditional interaction-order probabilities are estimated.}
    \label{fig:interactdiff++_architecture}
\end{figure*}

As illustrated in Figure~\ref{fig:interactdiff++_architecture}, \textsc{InteractDiff++} consists of three steps. First, reachability-constrained decoding retains multiple candidate paths for each agent. Second, probabilities of the decoding decisions are combined into a relative confidence weight for each retained path. Third, weighted paths are sampled to form joint mobility scenarios, from which we estimate the occurrence and relative order of future interactions. This procedure captures uncertainty over alternative futures without retraining the underlying diffusion model.

\subsection{Reachability-Constrained Multi-Path Decoding}
\label{subsec:reachability_decoding}
Unrestricted branching over the spatial vocabulary makes multi-path decoding expensive and can produce implausibly large movements. We therefore restrict each predicted departure to spatially reachable cells while retaining several candidate paths.

\subsubsection{Spatial Reachability}
The quadtree contains cells of different sizes, so geometric adjacency alone does not describe possible movements. Let $B(c)$ denote the rectangular region of cell $c\in\mathcal C$. We define the distance between two cells by
\begin{equation*}
    d_{\min}(c,c')
    =\min_{\mathbf x\in B(c),\,\mathbf y\in B(c')}
    \|\mathbf x-\mathbf y\|_2.
\end{equation*}
To determine the movement threshold, we collect Euclidean displacements between consecutive observations with a cell change, using only training data. For the synthetic datasets, consecutive observations are separated by five minutes.
Let $\mathcal D_{\mathrm{move}}$ denote these displacements, and define
\begin{equation*}
    \eta=Q_\alpha(\mathcal D_{\mathrm{move}}),
\end{equation*}
where $Q_\alpha$ is the empirical $\alpha$-quantile. A destination is considered reachable from cell $c$ when its minimum geometric distance from $c$ does not exceed $\eta$. Because a departure event moves to a different cell, the set of candidate destination cells is
\begin{equation*}
    \mathcal R(c)=
    \{c'\in\mathcal C\setminus\{c\}:d_{\min}(c,c')\leq\eta\}.
\end{equation*}
For the first future departure, the preceding cell is the agent's current cell. For later departures, it is the cell selected at the previous event. The threshold and reachable-cell sets are determined before inference and require no additional learnable parameters. 
During decoding, the model computes destination-cell logits only for reachable cells and the end-of-sequence (EOS) token, and applies softmax normalization over these candidates. Unreachable cells are excluded from selection. If no destination cell is reachable, EOS is the only valid option, and the agent remains in its last cell for the remaining prediction horizon. The resulting probabilities are used for both candidate selection and path-confidence estimation.

\smallskip\noindent\textbf{Multi-Path Generation.}
Starting from the current mobility state, we retain alternative predictions of the remaining dwell time and expand each future event using candidate reachable cells and departure durations. At each decoding step, candidate paths are expanded using alternative token predictions, scored using their decoding traces, and pruned to retain a bounded number of paths. The resulting candidate set for agent $u$ is
\begin{equation*}
    \mathcal T_u^t
    = \{\hat T_{u,\xi}^t\}_{\xi=1}^{\Xi_{u,t}},
    \qquad \Xi_{u,t}\leq\Xi,
\end{equation*}
where $\Xi$ is the maximum number of retained paths. Each retained path specifies a prediction of the remaining dwell time followed by an ordered sequence of future mobility events. These paths may differ in their departure times, visited cells, and dwell durations, allowing alternative future trajectories to be reconstructed over the same prediction horizon.

\subsection{Decoding-Trace Path Confidence}
The masked diffusion decoder does not provide an autoregressive likelihood for an entire future path. We instead score each retained path using the probabilities of the token decisions made during its decoding trace. Let $\mathcal A_{u,\xi}^t$ denote these scored decisions and $p_{\theta}(a\mid\mathsf S_a)$ the probability assigned to decision $a$ under the decoder state when it was made. For destination-cell decisions (including termination), probabilities are obtained by normalizing over reachable cells and EOS, while remaining-dwell and departure-duration decisions use their corresponding decoder distributions. 
Because paths can contain different numbers of predicted events, we use the mean log-confidence
\begin{equation*}
    \bar\ell(\hat T_{u,\xi}^t)
    =\frac{1}{|\mathcal A_{u,\xi}^t|}
     \sum_{a\in\mathcal A_{u,\xi}^t}
     \log p_{\theta}(a\mid\mathsf S_a).
\end{equation*}
We then normalize these scores over the retained paths:
\begin{equation*}
    \omega_{u,\xi}^t
    =\frac{\exp\bigl(\bar\ell(\hat T_{u,\xi}^t)\bigr)}
    {\sum_{j=1}^{\Xi_{u,t}}
    \exp\bigl(\bar\ell(\hat T_{u,j}^t)\bigr)}.
\end{equation*}
Thus $\sum_{\xi}\omega_{u,\xi}^t=1$. These are \emph{relative decoding-trace weights} over the retained paths, not exact trajectory probabilities. We use them as sampling weights for constructing future mobility scenarios.

\subsection{Probabilistic Interaction Construction}
\subsubsection{Sampling Joint Mobility Scenarios}
A mobility scenario specifies one retained future path for every agent. For scenario $m$, we independently sample a path index $\xi_u^{(m)}$ for each agent $u$ according to $\omega_{u,\xi}^t$. This yields a factorized approximation to the joint future distribution,
\begin{equation*}
    \widehat P(S_m)
    =\prod_{u\in\mathcal U}
    \omega_{u,\xi_u^{(m)}}^t.
\end{equation*}
After reconstructing the selected paths into dense trajectories, we apply the original strong- and weak-interaction rules to obtain the interaction observations in scenario $m$:
\begin{equation*}
    \mathcal I_w^{(m)}
    =\operatorname{Interact}\!\left(
      \left\{\hat X_{u,\xi_u^{(m)}}^{t+1:t+H}
      :u\in\mathcal U\right\}\right),
\end{equation*}
where $w$ denotes the forecast window. Enumerating every path combination would require up to $\prod_{u\in\mathcal U}\Xi_{u,t}$ scenarios, so we instead sample $R$ joint futures. Since each scenario is drawn according to the path weights, all sampled scenarios receive equal weight when estimating interaction probabilities.

\subsubsection{Interaction Occurrence Probability}
We estimate interaction occurrence probabilities at individual future time steps. Each interaction observation is identified by its agent pair, time step, and the spatial cells occupied by the corresponding agents. \textsc{Strong} and \textsc{weak} interactions are evaluated separately using their respective spatial conditions.
For an interaction observation $e$ in prediction window $w$, its occurrence probability is estimated as
\begin{equation*}
    \widehat P_w(e)
    =
    \frac{1}{R}
    \sum_{m=1}^{R}
    \mathbb I
    \left[
    e\text{ occurs in scenario }m
    \right].
\end{equation*}
Here, occurrence is determined from the time-step interaction observations represented by the continuous interactions in $\mathcal I_w^{(m)}$. Thus, an interaction receives a higher estimated probability when it occurs at the same time and locations in more sampled scenarios.

\subsubsection{Interaction Order Probability}
Interaction ordering concerns the relative start times of distinct interactions rather than individual time-step observations. We therefore group consecutive observations involving the same agent pair and spatial cells into one continuous interaction. Each sampled scenario produces a possible sequence of such interactions, ordered by their start times.

\smallskip\noindent 
To evaluate ordering uncertainty, we identify corresponding interactions between the ground truth and each sampled scenario using one-to-one temporal-overlap matching. For each pair of ground-truth interactions, we estimate the probability of their relative order from the scenarios in which both interactions are matched. Specifically, the probability is the proportion of these scenarios that predict the corresponding order. If no scenario matches both interactions, the ordering probability is undefined. The detailed matching and evaluation protocol is described in Section~\ref{sec:experiments}.

\subsection{Inference Complexity}

The additional computational cost of \textsc{InteractDiff++} arises from multi-path decoding and interaction construction across sampled joint mobility scenarios.
For each agent, the historical representation is computed once and shared across candidate paths. Let $L$ and $K$ denote the historical and future event lengths, $d$ the hidden dimension, and $\ell$ the number of Transformer layers. Let $P$ denote the total number of denoiser evaluations across retained and intermediate candidate paths.
The inference cost is approximately
\begin{equation*}
    O\left(
    \ell L^2d+P\ell K^2d
    \right),
\end{equation*}
where the first term corresponds to shared history encoding and the second to future-event denoising.
Reachability constraints restrict the destination logits to admissible cells. Consequently, the cell-scoring cost depends on the candidate sets encountered during decoding rather than requiring the full spatial vocabulary at every decision.

\smallskip\noindent 
For $N$ agents and a prediction horizon of $H$ time steps, interaction construction requires $O(N^2H)$ operations per scenario. Across $R$ sampled scenarios, the worst-case interaction-construction cost is therefore $O(RN^2H)$. 
By retaining at most $\Xi$ final paths per agent and sampling $R$ joint scenarios, \textsc{InteractDiff++} avoids enumerating all possible combinations of agent paths, which could require up to $\prod_{u\in\mathcal U}\Xi_{u,t}$ joint futures.
\section{Experimental Evaluation}
\label{sec:experiments}

This section outlines the research questions, datasets, baselines, evaluation metrics, experimental setup, and results. Specifically, Section~\ref{subsec:research_question} presents the research questions. In Section~\ref{subsec:datasets}, we describes the datasets, preprocessing, and data splitting. We evaluate \textsc{InteractDiff} on deterministic ST-IOP in Section~\ref{subsec:Evaluate_InteractDiff}, covering baseline comparisons, ablation studies, sensitivity analyses, and generalization to held-out agents. Finally, Section~\ref{subsec:Evaluate_InteractDiff++} examines \textsc{InteractDiff++} on probabilistic ST-IOP, focusing on multi-path coverage as well as probabilistic interaction occurrence and ordering.

\subsection{Research Questions}
\label{subsec:research_question}
We organize the experiments around five questions.
\begin{itemize}[leftmargin=16pt]
    \item \textbf{Q1:} How accurately does \textsc{InteractDiff} predict future trajectories, interactions, and interaction orders on ST-IOP problem compared with existing methods across different environments? Is it effective under both same-cell \textsc{strong} interactions and relaxed spatial-proximity \textsc{weak} interactions? 
    \item \textbf{Q2:} How do individual model components contribute to the performance of \textsc{InteractDiff}?
    \item \textbf{Q3:} How sensitive is \textsc{InteractDiff} to the lookback window, prediction horizon, interaction-overlap threshold, and spatial granularity?
    \item \textbf{Q4:} How well does \textsc{InteractDiff} generalize to held-out agents excluded from training?
    \item \textbf{Q5:} How effectively does \textsc{InteractDiff++} represent alternative mobility futures and quantify uncertainty in future interaction occurrence and order?
\end{itemize}

\subsection{Datasets, Preprocessing and Splitting}
\label{subsec:datasets}
This subsection provides experimental details on the datasets and preprocessing, covering spatial discretization using a quadtree, mobility event and interaction construction, and data splitting. 

\subsubsection{Datasets}
We evaluate \textsc{InteractDiff} on three simulated human mobility datasets and two real-world taxi trajectory datasets, while \textsc{InteractDiff++} is evaluated solely on simulated datasets for illustration. The simulated datasets provide controlled mobility observations and complete agent trajectories, while the real-world datasets allow us to examine the applicability of the framework to observed mobility patterns with different temporal resolutions and trajectory characteristics. 

\smallskip\noindent\textbf{Simulator Benchmark.}
We construct our primary benchmark using the Patterns of Life simulator~\cite{amiri2024pol} and the open-source mobility dataset generation toolkit.\footnote{\url{https://github.com/onspatial/generate-mobility-dataset}}
The simulator generates human mobility trajectories based on activity patterns and configurable urban environments. We consider three metropolitan regions: Atlanta (ATL Metro), San Francisco (SFCO), and Beijing. For each region, we simulate 3,000 agents under identical behavioral configurations and retain 30 days of mobility observations. All simulated trajectories are sampled at five-minute intervals, producing 288 observations per agent per day and approximately 25.9 million location records per dataset. Although the behavioral configurations are shared, the three regions exhibit different spatial distributions and mobility characteristics, providing heterogeneous environments for evaluating ST-IOP.

\smallskip\noindent\textbf{Real-World Mobility Data.}
To assess the applicability of \textsc{InteractDiff} to observed mobility data, we conduct additional experiments on two public taxi trajectory datasets from Rome \cite{bracciale2014crawdadrome}  and Porto \cite{porto2015dataset}.
The Rome dataset contains GPS observations collected during February--March 2014. We construct one-minute trajectory sequences using observed GPS readings, retaining the nearest reading within a 15-second tolerance of each sampling timestamp. The resulting dataset contains approximately 3.0 million retained observations.
The Porto dataset contains taxi trajectories collected from July 2013 to June 2014. We reconstruct trajectories at their native 15-second resolution and remove invalid, duplicated, and discontinuous observations. After preprocessing, the full Porto collection contains approximately 82.4 million observations.  For consistency with the other datasets, we restrict our experiments to July 1--30, 2013, yielding approximately 6.6 million retained observations in the experimental subset.

\smallskip\noindent Unlike the complete simulated trajectories, the real-world datasets contain incomplete recording periods and irregular observation availability. We therefore construct samples only from eligible contiguous segments without interpolating across missing trajectories. 

\renewcommand{\thefootnote}{\fnsymbol{footnote}} 
\begin{table*}[t]
\centering
\caption{Statistics of the datasets, spatial discretization configurations, and resulting quadtrees. Spatial tokens denote all occupied leaf cells in the quadtree.}
\label{tab:dataset_statistics}
\begin{tabular*}{\textwidth}{@{\extracolsep{\fill}}lrrrrr}
\toprule
\textbf{Statistic} &
\textbf{ATL Metro} &
\textbf{SFCO} &
\textbf{Beijing} &
\textbf{Rome} &
\textbf{Porto} \\
\midrule

\multicolumn{6}{l}{\textbf{\textit{Mobility Data}}} \\
Agents
    & 3,000 & 3,000 & 3,000 & 316 & 430 \\
Duration (days)
    & 30 & 30 & 30 & 30 & 30\footnotemark[1] \\
Retained records
    & 25.9M & 25.9M & 25.9M & 3.0M & 6.6M \\
Sampling interval
    & 5 min & 5 min & 5 min & 1 min & 15 sec \\
\midrule
\multicolumn{6}{l}{\textbf{\textit{Spatial Discretization}}} \\
Maximum depth $D$
    & 14 & 13 & 14 & 8 & 8 \\
Leaf capacity $\beta$
    & 4 & 4 & 4 & 64 & 64 \\
Finest cell width (m)
    & 1.62 & 1.57 & 2.43 & 256 & 256 \\
Total quadtree nodes
    & 38,753 & 69,093 & 41,073 & 29,729 & 26,993 \\
Spatial tokens (occupied leaves)
    & 18,485 & 31,519 & 18,137 & 7,904 & 7,242 \\
\bottomrule
\end{tabular*}
\end{table*}
\footnotetext[1]{While the original Porto dataset contains 365 days of taxi records, we restrict our experiments to 30 days, to maintain consistency across datasets.}
\renewcommand{\thefootnote}{\arabic{footnote}} 
\setcounter{footnote}{0} 

\subsubsection{Quadtree and Trajectories}
We discretize the spatial domain of each dataset using a point-region (PR) quadtree constructed from unique location coordinates. Each valid location observation is mapped to a quadtree leaf cell, whose identifier serves as a discrete spatial token for mobility modeling. Unlike fixed-grid partitioning, the quadtree adaptively subdivides the spatial domain, producing finer cells in dense regions and coarser cells in sparse regions.

\smallskip\noindent
For the simulated datasets, we construct quadtrees using the unique coordinates over the 30-day simulation period, with a leaf capacity of 4 and maximum depths of 13--14. This yields 18,485, 31,519, and 18,137 occupied leaf cells for ATL Metro, SFCO, and Beijing, respectively.
For the real-world datasets, we construct quadtrees from the unique cleaned GPS coordinates over their respective 30-day observation periods, using a leaf capacity of 64 and a maximum depth of 8. The resulting spatial vocabularies contain 7,904 and 7,242 leaf cells for Rome and Porto, respectively. The spatial partitions are constructed using coordinates from all agents and dates within the selected periods, while the corresponding validation and test trajectories remain excluded from model training.

\smallskip\noindent
We then aggregate consecutive observations mapped to the same quadtree cell into mobility events, each represented by a cell identifier and its dwell duration. This event-level representation reduces redundant observations of stationary locations while preserving the sequence and duration of spatial transitions. Table~\ref{tab:dataset_statistics} summarizes the dataset characteristics and spatial discretization statistics.

\subsubsection{Interaction Construction}
We construct spatio-temporal interactions from cell-based trajectories using the definitions introduced in Section~\ref{sec:problem}. We consider two interaction types. A \textsc{strong} interaction occurs when two agents occupy the same quadtree leaf cell at the same timestamp. A \textsc{weak} interaction occurs when two agents occupy distinct leaf cells sharing the same immediate parent cell. \textsc{strong} and \textsc{weak} interactions are mutually exclusive.
For both interaction types, we require the corresponding spatial condition to hold for at least $\delta$ consecutive time steps. In the main experiments, we set $\delta=1$, corresponding to one observation interval: 5 minutes for the simulated datasets,
1 minute for Rome, and 15 seconds for Porto.
Each interaction has the information of the participating agents (who), spatial information (where), and interaction start and end times (when and how long). The same construction procedure is applied to ground-truth and predicted trajectories to ensure consistent evaluation. 

\subsubsection{Data Splitting}
All five datasets follow a chronological split of 20 training days, 5 validation days, and 5 test days. We additionally partition 20\% agents as held-out set, and held-out agents are evaluated separately during the test period. Note the quadtree partitions are constructed from the selected datasets before splitting trajectory samples and are shared across agent cohorts and temporal splits. Consequently, the held-out evaluation measures generalization to unseen agents under a common spatial vocabulary.
Table~\ref{tab:traj_statistics} summarizes the number of trajectory prediction instances obtained after preprocessing and data splitting. These counts represent eligible prediction windows rather than independent trajectories, and depend on the observation availability, sampling frequency, and trajectory continuity. For interaction prediction, Table~\ref{tab:edge_stats} summarizes the \textsc{Strong} and \textsc{Weak} interaction statistics for each dataset and data split.

\begin{table}[t]
  \centering
  \caption{Number of trajectory prediction instances across data splits.}
  \label{tab:traj_statistics}
  \begin{tabular*}{\textwidth}{@{\extracolsep{\fill}}lrrrrr}
    \toprule
    \textbf{Dataset} & {\textbf{Training}} & {\textbf{Validation}} & {\textbf{Testing}} & {\textbf{Heldout}} & {\textbf{Total}} \\
    \midrule
    ATL Metro & 1,144,800 & 280,800 & 93,600  & 23,400  & 1,542,600 \\
    SFCO      & 1,144,800 & 280,800 & 93,600  & 23,400  & 1,542,600 \\
    Beijing   & 1,144,800 & 280,800 & 93,600  & 23,400  & 1,542,600 \\
    Rome      & 283,914  & 67,905  & 67,323  & 17,985  & 437,127  \\
    Porto     & 148,696 & 34,165 & 32,908 & 7,109 & 222,878 \\
    \bottomrule
  \end{tabular*}
  \vspace{-8pt}
\end{table}

\begin{table*}[htbp!]
\centering
\caption{Number of interactions across datasets by split and interaction type.}
\label{tab:edge_stats}
\renewcommand{\arraystretch}{1.12}
\begin{tabular*}{\textwidth}{@{\extracolsep{\fill}}llrrrrr}
\toprule
\textbf{Dataset} & \textbf{Type} & \textbf{Training} & \textbf{Validation} & \textbf{Testing} & \textbf{Heldout} & \textbf{Total} \\
\midrule
\multirow{2}{*}{ATL Metro}
  & \textsc{Strong} & 2,799,842 & 723,293 & 657,702 & 37,498 & 4,218,335 \\
  & \textsc{Weak}   & 5,152,363 & 1,351,148 & 1,265,044 & 81,125 & 7,849,680 \\
\addlinespace[4pt]
\multirow{2}{*}{SFCO}
  & \textsc{Strong} & 2,458,979 & 625,356 & 563,548 & 34,769 & 3,682,652 \\
  & \textsc{Weak}   & 3,955,896 & 1,017,648 & 926,679 & 58,481 & 5,958,704 \\
\addlinespace[4pt]
\multirow{2}{*}{Beijing}
  & \textsc{Strong} & 2,938,521 & 744,346 & 678,321 & 43,957 & 4,405,145 \\
  & \textsc{Weak}   & 4,875,505 & 1,240,958 & 1,150,341 & 67,051 & 7,333,855 \\
\addlinespace[4pt]
\multirow{2}{*}{Rome}
  & \textsc{Strong} & 423,849 & 105,098 & 91,400 & 5,790 & 626,137 \\
  & \textsc{Weak}   & 340,842 & 81,049 & 78,598 & 5,203 & 505,692 \\
\addlinespace[4pt]
\multirow{2}{*}{Porto}
  & \textsc{Strong} & 307,375 & 65,839 & 66,051 & 3,456 & 442,721 \\
  & \textsc{Weak}   & 503,771 & 106,954 & 109,250 & 5,438 & 725,413 \\
\bottomrule
\end{tabular*}
\end{table*}

\subsection{Evaluation of \textsc{InteractDiff}: Deterministic ST-IOP}
\label{subsec:Evaluate_InteractDiff}
In this subsection, we describe the two types of baselines used in our experiments, followed by the evaluation metrics and implementation details. Finally, we present the experimental results and discussion, covering the performance of \textsc{InteractDiff}, ablation studies, sensitivity analyses, and generalization to held-out agents.

\subsubsection{Baselines}
We compare \textsc{InteractDiff} with two groups of baselines: trajectory-based forecasting methods and temporal link prediction methods.

\smallskip\noindent\textbf{Trajectory-based Baselines.} These baselines first predict individual trajectories and then derive future interactions using the exact same procedure as \textsc{InteractDiff}. Therefore, differences in interaction prediction performance mainly reflect differences in the quality of future mobility forecasting.
\begin{itemize}[leftmargin=*]
    \item \textsc{Markov} \cite{gambs2012next}: A commonly used model for sequence prediction. It considers each location as a state and makes predictions based on a transition matrix between these states.
    \item \textsc{LSTM} \cite{hochreiter1997long}: A recurrent neural network with long short-term memory units to encode historical trajectory information and predict future mobility.
    \item \textsc{AttnLSTM} \cite{luong2015effective}: An LSTM-based model with an attention mechanism over historical trajectory states, allowing the model to focus on more relevant parts of the observed history.
    \item \textsc{GRU} \cite{cho2014learning}: A variant of RNN with gated recurrent units to model sequential mobility patterns and forecast future trajectories.
    \item \textsc{FLASHBACK++} \cite{deng2023robust}: A semantic RNN-based mobility prediction model that captures long-term periodic patterns by “flashing back” to historical contexts similar to the current state. We adapt it to operate on our spatial discretized cells.
    \item \textsc{THP} \cite{zuo2020transformer}: A Transformer-based temporal point process that models event types and occurrence times. We treat quadtree cell entries as typed events and dwell durations as inter-event gaps, then autoregressively predict future cells and waiting times.
    \item \textsc{DSTPP} \cite{yuan2023spatio}: A diffusion-based spatio-temporal point process model that jointly denoises the time gap and location of the next event. We adapt it by treating each event as a cell-dwell pair, where the cell centroid is the event location and the dwell duration is the inter-event time. 
    \item \textsc{DiffTraj} \cite{zhu2023difftraj}:  A diffusion model that generates continuous GPS trajectories using a U-Net denoiser. We adapt it for forecasting by conditioning on observed cell-centroid history and dwell features, generating future coordinates at the dataset’s sampling interval, and mapping them back to quadtree cells.
    \item \textsc{GenMove} \cite{long2026one}: A masked conditional diffusion framework that supports multiple mobility tasks through spatial embeddings and historical context. Our adapted implementation uses quadtree-cell embeddings and masks the entire future during forecasting, decoding the generated embeddings into future cells. 
\end{itemize}

\smallskip\noindent\textbf{Temporal Link Prediction Baselines.} 
We also compare against temporal link prediction baselines that directly predict future edges. Because these methods do not generate individual trajectories, trajectory metrics are inapplicable. Their interaction prediction and ordering performance are reported in a separate table.
\begin{itemize}[leftmargin=*]
    \item \textsc{TGN} \cite{rossi2020temporal}: A neural temporal graph model for link prediction that maintains dynamic node memories and updates them using historical edges.
    \item \textsc{EdgeBank} \cite{poursafaei2022towards}: A memory-based temporal link prediction baseline. It predicts future interactions by retaining recently observed historical interactions within a fixed memory window. 
    \item \textsc{DyGFormer} \cite{yu2023towards}: A Transformer-based dynamic graph model for temporal link prediction. We include it as a stronger sequence-modeling baseline for future interaction prediction.
\end{itemize}

\subsubsection{Evaluation Metrics}
\label{subsec:evaluation_metrics}

We evaluate \textsc{InteractDiff} along three dimensions: (i) trajectory forecasting, (ii) interaction prediction, and (iii) interaction-order prediction. The probabilistic evaluation of \textsc{InteractDiff++} is presented separately.

\smallskip\noindent\textbf{Trajectory Forecasting Metrics.}
For trajectory-based methods, we first evaluate the quality of predicted future mobility. Let $X_u^{t+1:t+H}$ and $\hat{X}_u^{t+1:t+H}$ denote the ground-truth and predicted sequences of spatial cell IDs over the next $H$ time steps, respectively. We report trajectory accuracy \textbf{TrajAcc}$[\uparrow]$
\begin{equation*}
    \mathrm{TrajAcc} 
    =
    \frac{1}{|\mathcal{S}|}
    \sum_{(u,t)\in \mathcal{S}}
    \mathbb{I}
    \left[
    \hat{X}_u^{t+1:t+H}
    =
    X_u^{t+1:t+H}
    \right],
\end{equation*}
where $\mathcal{S}$ is the set of evaluated instances. This metric counts a prediction as correct only if the entire predicted future sequence matches the ground truth for each instance.

\smallskip\noindent We also evaluate remaining-dwell prediction. Let $r_u^t$ be the ground-truth remaining dwell time and $\hat{r}_u^t$ be the predicted remaining dwell time. Remaining dwell mean absolute error is \textbf{RemMAE}$[\downarrow]$
\begin{equation*}
    \mathrm{RemMAE}
    =
    \frac{1}{|\mathcal{S}|}
    \sum_{(u,t)\in \mathcal{S}}
    \left|
    \hat{r}_u^t - r_u^t
    \right|.
\end{equation*}

\smallskip\noindent\textbf{Interaction Prediction Metrics.}
We evaluate interaction prediction using \textbf{Precision}$[\uparrow]$, \textbf{Recall}$[\uparrow]$, and \textbf{F1-score}$[\uparrow]$, computed separately for \textsc{strong} and \textsc{weak} interactions.
Within each forecasting window, an interaction at a time step is correctly predicted if its agent pair, time step and spatial cells of both agents match the ground truth.
Let $\mathcal{I}_w$ and $\hat{\mathcal{I}}_w$ denote the ground-truth and predicted interaction sets for forecasting window $w$, respectively, expanded into individual pair, cell, time-step observations. For each interaction type, we compute
\begin{equation*}
\begin{aligned}
    \mathrm{Precision} &=
    \frac{
        \sum_{w\in\mathcal{W}}
        |\hat{\mathcal{I}}_w \cap \mathcal{I}_w|
    }{
        \sum_{w\in\mathcal{W}}
        |\hat{\mathcal{I}}_w|
    }, \quad
    \mathrm{Recall} &=
    \frac{
        \sum_{w\in\mathcal{W}}
        |\hat{\mathcal{I}}_w \cap \mathcal{I}_w|
    }{
        \sum_{w\in\mathcal{W}}
        |\mathcal{I}_w|
    },\quad
    \mathrm{F1} &=
    \frac{
        2\cdot\mathrm{Precision}\cdot\mathrm{Recall}
    }{
        \mathrm{Precision}+\mathrm{Recall}
    },
\end{aligned}
\end{equation*}
where $\mathcal{W}$ is the set of evaluated forecasting windows. Note because temporal link prediction baselines do not predict future locations, we evaluate them using pair-level interaction metrics that only require matching agent pairs and time steps, without enforcing spatial cell agreement.

\smallskip\noindent\textbf{Interaction Order Metrics.}
We evaluate interaction-order prediction using \textbf{Kendall's $\tau$}$[\uparrow]$ and \textbf{Spearman's $\rho$}$[\uparrow]$, computed separately for \textsc{strong} and \textsc{weak} interactions.
Within each forecasting window, consecutive observations sharing the same agent pair and spatial cells are grouped into one continuous interaction. Predicted and ground-truth interactions are matched one-to-one. A valid match requires the same interaction identity and at least one overlapping time step. When multiple assignments are possible, we maximize total temporal overlap, using the number of matched interactions to break ties.
The matched interactions are ranked by increasing start time, with ties resolved by decreasing duration and canonical interaction identity. We then compare their predicted and ground-truth rankings using Kendall's $\tau$ and Spearman's $\rho$.
Let $m_w$ denote the number of matched episodes in window $w$, and let $C_w$ and $D_w$ be the numbers of concordant and discordant pairs among these episodes, respectively. Kendall's $\tau$ is computed as
\begin{equation*}
    \tau =
    \frac{
        \sum_{w\in\mathcal{W}_{+}}(C_w-D_w)
    }{
        \sum_{w\in\mathcal{W}_{+}}\binom{m_w}{2}
    },
\end{equation*}
where $\mathcal{W}_{+}= \{w\in\mathcal{W}:m_w\geq 2\}$. Only pairs of episodes belonging to the same forecasting window are compared. A pair is concordant if its predicted and ground-truth relative orders agree, and discordant otherwise.
For Spearman's $\rho$, we restrict both sequences to the matched episodes and recompute their consecutive ranks. Let $p_{w,i}$ and $r_{w,i}$ denote the predicted and ground-truth ranks of matched episode $i$ in window $w$. The window-level correlation is
\begin{equation*}
    \rho_w =
    \frac{
    \sum_{i=1}^{m_w}
    (p_{w,i}-\bar{p}_w)(r_{w,i}-\bar{r}_w)
    }{
    \sqrt{\sum_{i=1}^{m_w}(p_{w,i}-\bar{p}_w)^2}
    \sqrt{\sum_{i=1}^{m_w}(r_{w,i}-\bar{r}_w)^2}
    },
\end{equation*}
where $\bar{p}_w$ and $\bar{r}_w$ are the mean predicted and ground-truth ranks, respectively. The reported Spearman correlation is
\begin{equation*}
    \rho =
    \frac{1}{|\mathcal{W}_{+}|}
    \sum_{w\in\mathcal{W}_{+}}\rho_w.
\end{equation*}

\subsubsection{Implementation Details and Environment}
\paragraph{Model and Prediction Settings.} \textsc{InteractDiff} uses 128-dimensional embeddings, a 2-layer Transformer history encoder, and a 2-layer Transformer denoising decoder, each with 4 attention heads and dropout 0.1. We assign equal weights of $1.0$ to the terms in the training objective. 
For the simulated datasets, the model observes $L=32$ historical mobility events and forecasts $H=36$ five-minute steps (3 hours), using up to $K=12$ future event slots. This choice suits dwell-heavy trajectories, in which agents often remain in the same cell across multiple time steps. For the real-world datasets, taxi trip durations are much shorter. Therefore, for Rome, we use $L=10$ historical mobility events and predict the future $H=5$ one-minute steps with up to $K=5$ future event slots, whereas Porto uses $L=20$ historical events and forecasts $H=10$ 15-second steps with up to $K=10$ future event slots.

\paragraph{Masking and Inference Setting.} We use 50 diffusion steps. During training, a diffusion step $s$ is uniformly sampled from $\{1,\ldots,50\}$, and each eligible future event slot is independently masked with probability $s/50$. The cell and duration of a selected event are masked jointly. At inference, all future event slots are initially masked, and the target number of masked slots decreases linearly over the 50-step denoising schedule. At each decoding iteration, the model reveals the slots with the highest predicted cell confidence.

\paragraph{Optimization and Environment.} We train \textsc{InteractDiff} using AdamW for 20 epochs with a learning rate of $10^{-3}$, weight decay of $10^{-4}$, and batch size 128. All results are averaged across 3 random seed runs. Experiments are conducted on a Linux server equipped with NVIDIA RTX A6000 GPUs using Python 3.10.

\definecolor{improvteal}{HTML}{0E7C7B}
\definecolor{improvred}{HTML}{B5143C}

\begin{table*}[t]
\centering
\caption{Performance of \textsc{InteractDiff} relative to trajectory-based baselines on the simulated datasets. The best and second-best results are highlighted in \textbf{bold} and \underline{underlined}, respectively. Improve (\%) is the relative gain of \textsc{InteractDiff} over the best baseline (relative error
reduction for RemMAE). \textsc{Markov} is deterministic and yields identical results across runs.}
\label{tab:traj_baseline_sim}
\footnotesize
\setlength{\tabcolsep}{4pt}
\renewcommand{\arraystretch}{1.35}
\resizebox{\textwidth}{!}{%
\begin{tabular}{l|l|cc|ccc|ccc}
\Xhline{1pt}
\multirow{2}{*}{\textbf{\textsc{Data}}} & \multirow{2}{*}{\textbf{\textsc{Model}}} & \multicolumn{2}{c|}{\textbf{\textsc{Trajectory Pred.}}}
& \multicolumn{3}{c|}{\textbf{\textsc{Strong Interactions}}}
& \multicolumn{3}{c}{\textbf{\textsc{Weak Interactions}}} \\
\cline{3-10}
&& \textbf{\textsc{TrajAcc}} & \textbf{\textsc{RemMAE}} & \textbf{\textsc{F1}} & $\boldsymbol{\tau}$ & $\boldsymbol{\rho}$ & \textbf{\textsc{F1}} & $\boldsymbol{\tau}$ & $\boldsymbol{\rho}$ \\
\hline
& \textsc{Markov} & $0.517\pm0.000$ & $5.744\pm0.000$ & $0.330\pm0.000$ & $0.361\pm0.000$ & $0.479\pm0.000$ & $0.758\pm0.000$ & $0.366\pm0.000$ & $0.446\pm0.000$ \\
& \textsc{LSTM} & $\underline{0.585\pm0.002}$ & $\underline{3.052\pm0.015}$ & $\underline{0.725\pm0.010}$ & $\underline{0.848\pm0.002}$ & $\underline{0.848\pm0.005}$ & $\underline{0.842\pm0.001}$ & $\underline{0.828\pm0.002}$ & $\underline{0.857\pm0.003}$ \\
& \textsc{GRU} & $0.581\pm0.002$ & $3.122\pm0.031$ & $0.715\pm0.017$ & $0.843\pm0.002$ & $0.838\pm0.002$ & $0.837\pm0.004$ & $0.822\pm0.003$ & $0.848\pm0.004$ \\
& \textsc{AttnLSTM} & $0.580\pm0.000$ & $3.134\pm0.025$ & $0.711\pm0.009$ & $0.844\pm0.002$ & $0.840\pm0.005$ & $0.837\pm0.002$ & $0.826\pm0.001$ & $0.853\pm0.004$ \\
& \textsc{Flashback++} & $0.583\pm0.002$ & $3.111\pm0.008$ & $0.708\pm0.015$ & $0.839\pm0.002$ & $0.833\pm0.004$ & $0.834\pm0.000$ & $0.819\pm0.002$ & $0.844\pm0.004$ \\
& \textsc{THP} & $0.054\pm0.008$ & $7.171\pm0.115$ & $0.581\pm0.005$ & $0.309\pm0.006$ & $0.356\pm0.020$ & $0.687\pm0.003$ & $0.284\pm0.005$ & $0.384\pm0.014$ \\
& \textsc{DSTPP} & $0.335\pm0.049$ & $7.345\pm0.107$ & $0.498\pm0.002$ & $0.232\pm0.015$ & $0.244\pm0.006$ & $0.591\pm0.006$ & $0.211\pm0.018$ & $0.243\pm0.016$ \\
& \textsc{DiffTraj} & $0.152\pm0.020$ & $18.415\pm0.679$ & $0.137\pm0.019$ & $0.201\pm0.022$ & $0.251\pm0.010$ & $0.219\pm0.021$ & $0.173\pm0.025$ & $0.243\pm0.012$ \\
& \textsc{GenMove} & $0.106\pm0.048$ & $18.411\pm2.068$ & $0.520\pm0.081$ & $0.295\pm0.008$ & $0.333\pm0.012$ & $0.639\pm0.049$ & $0.271\pm0.001$ & $0.339\pm0.004$ \\
& \textbf{\textsc{InteractDiff}} & $\mathbf{0.760\pm0.002}$ & $\mathbf{1.690\pm0.022}$ & $\mathbf{0.935\pm0.002}$ & $\mathbf{0.979\pm0.001}$ & $\mathbf{0.882\pm0.005}$ & $\mathbf{0.934\pm0.000}$ & $\mathbf{0.958\pm0.001}$ & $\mathbf{0.887\pm0.004}$ \\
\Xhline{0.8pt}
\rowcolor{gray!10}\cellcolor{white}\multirow{-11}{*}{\rotatebox{90}{\textbf{\textsc{ATL Metro}}}}
& \textbf{Improve (\%)} & $\textcolor{improvteal}{\mathbf{29.9}}$ & $\textcolor{improvteal}{\mathbf{44.6}}$ & $\textcolor{improvteal}{\mathbf{29.0}}$ & $\textcolor{improvteal}{\mathbf{15.4}}$ & $\textcolor{improvteal}{\mathbf{4.0}}$ & $\textcolor{improvteal}{\mathbf{11.0}}$ & $\textcolor{improvteal}{\mathbf{15.7}}$ & $\textcolor{improvteal}{\mathbf{3.6}}$ \\
\Xhline{0.8pt}
& \textsc{Markov} & $0.499\pm0.000$ & $5.726\pm0.000$ & $0.261\pm0.000$ & $0.371\pm0.000$ & $0.555\pm0.000$ & $0.703\pm0.000$ & $0.330\pm0.000$ & $0.524\pm0.000$ \\
& \textsc{LSTM} & $\underline{0.553\pm0.003}$ & $\underline{3.002\pm0.022}$ & $0.637\pm0.021$ & $\underline{0.844\pm0.006}$ & $\underline{0.838\pm0.003}$ & $\underline{0.805\pm0.004}$ & $\underline{0.839\pm0.004}$ & $\underline{0.855\pm0.001}$ \\
& \textsc{GRU} & $0.550\pm0.006$ & $3.085\pm0.059$ & $\underline{0.637\pm0.010}$ & $0.835\pm0.008$ & $0.825\pm0.006$ & $0.798\pm0.001$ & $0.831\pm0.005$ & $0.843\pm0.001$ \\
& \textsc{AttnLSTM} & $0.553\pm0.001$ & $3.068\pm0.053$ & $0.616\pm0.008$ & $0.837\pm0.003$ & $0.833\pm0.002$ & $0.800\pm0.004$ & $0.833\pm0.002$ & $0.842\pm0.004$ \\
& \textsc{Flashback++} & $0.550\pm0.002$ & $3.047\pm0.013$ & $0.621\pm0.014$ & $0.833\pm0.008$ & $0.827\pm0.004$ & $0.796\pm0.001$ & $0.828\pm0.005$ & $0.838\pm0.001$ \\
& \textsc{THP} & $0.065\pm0.004$ & $6.993\pm0.082$ & $0.455\pm0.006$ & $0.308\pm0.016$ & $0.343\pm0.014$ & $0.646\pm0.004$ & $0.262\pm0.016$ & $0.337\pm0.020$ \\
& \textsc{DSTPP} & $0.337\pm0.066$ & $7.661\pm0.088$ & $0.507\pm0.023$ & $0.179\pm0.006$ & $0.211\pm0.009$ & $0.582\pm0.014$ & $0.185\pm0.006$ & $0.236\pm0.009$ \\
& \textsc{DiffTraj} & $0.095\pm0.009$ & $20.347\pm0.458$ & $0.092\pm0.011$ & $0.124\pm0.008$ & $0.160\pm0.011$ & $0.108\pm0.019$ & $0.088\pm0.009$ & $0.141\pm0.013$ \\
& \textsc{GenMove} & $0.166\pm0.051$ & $14.853\pm1.935$ & $0.431\pm0.063$ & $0.270\pm0.006$ & $0.284\pm0.021$ & $0.654\pm0.039$ & $0.263\pm0.012$ & $0.298\pm0.018$ \\
& \textbf{\textsc{InteractDiff}} & $\mathbf{0.714\pm0.001}$ & $\mathbf{1.672\pm0.005}$ & $\mathbf{0.895\pm0.001}$ & $\mathbf{0.983\pm0.002}$ & $\mathbf{0.902\pm0.002}$ & $\mathbf{0.913\pm0.001}$ & $\mathbf{0.975\pm0.001}$ & $\mathbf{0.910\pm0.003}$ \\
\Xhline{0.8pt}
\rowcolor{gray!10}\cellcolor{white}\multirow{-11}{*}{\rotatebox{90}{\textbf{\textsc{SFCO}}}}
& \textbf{Improve (\%)} & $\textcolor{improvteal}{\mathbf{29.1}}$ & $\textcolor{improvteal}{\mathbf{44.3}}$ & $\textcolor{improvteal}{\mathbf{40.5}}$ & $\textcolor{improvteal}{\mathbf{16.4}}$ & $\textcolor{improvteal}{\mathbf{7.6}}$ & $\textcolor{improvteal}{\mathbf{13.4}}$ & $\textcolor{improvteal}{\mathbf{16.2}}$ & $\textcolor{improvteal}{\mathbf{6.5}}$ \\
\Xhline{0.8pt}
& \textsc{Markov} & $0.496\pm0.000$ & $5.885\pm0.000$ & $0.302\pm0.000$ & $0.311\pm0.000$ & $0.435\pm0.000$ & $0.725\pm0.000$ & $0.286\pm0.000$ & $0.392\pm0.000$ \\
& \textsc{LSTM} & $0.572\pm0.001$ & $\underline{3.111\pm0.035}$ & $\underline{0.705\pm0.014}$ & $\underline{0.851\pm0.001}$ & $\underline{0.856\pm0.005}$ & $\underline{0.823\pm0.000}$ & $\underline{0.836\pm0.001}$ & $\underline{0.855\pm0.003}$ \\
& \textsc{GRU} & $\underline{0.574\pm0.001}$ & $3.150\pm0.073$ & $0.690\pm0.010$ & $0.843\pm0.001$ & $0.842\pm0.001$ & $0.815\pm0.005$ & $0.829\pm0.006$ & $0.848\pm0.004$ \\
& \textsc{AttnLSTM} & $0.570\pm0.000$ & $3.154\pm0.023$ & $0.702\pm0.002$ & $0.846\pm0.000$ & $0.843\pm0.002$ & $0.818\pm0.002$ & $0.833\pm0.002$ & $0.848\pm0.001$ \\
& \textsc{Flashback++} & $0.573\pm0.002$ & $3.122\pm0.034$ & $0.682\pm0.004$ & $0.835\pm0.002$ & $0.828\pm0.001$ & $0.810\pm0.003$ & $0.822\pm0.004$ & $0.838\pm0.004$ \\
& \textsc{THP} & $0.059\pm0.002$ & $7.221\pm0.069$ & $0.560\pm0.003$ & $0.343\pm0.012$ & $0.418\pm0.006$ & $0.661\pm0.004$ & $0.320\pm0.007$ & $0.430\pm0.005$ \\
& \textsc{DSTPP} & $0.302\pm0.040$ & $7.627\pm0.042$ & $0.503\pm0.011$ & $0.218\pm0.022$ & $0.258\pm0.015$ & $0.580\pm0.003$ & $0.204\pm0.009$ & $0.266\pm0.007$ \\
& \textsc{DiffTraj} & $0.128\pm0.030$ & $19.737\pm1.531$ & $0.112\pm0.022$ & $0.195\pm0.028$ & $0.250\pm0.025$ & $0.159\pm0.028$ & $0.147\pm0.041$ & $0.209\pm0.048$ \\
& \textsc{GenMove} & $0.096\pm0.037$ & $18.020\pm1.731$ & $0.544\pm0.064$ & $0.288\pm0.005$ & $0.327\pm0.015$ & $0.628\pm0.045$ & $0.292\pm0.005$ & $0.354\pm0.012$ \\
& \textbf{\textsc{InteractDiff}} & $\mathbf{0.757\pm0.002}$ & $\mathbf{1.617\pm0.004}$ & $\mathbf{0.920\pm0.001}$ & $\mathbf{0.980\pm0.001}$ & $\mathbf{0.896\pm0.003}$ & $\mathbf{0.918\pm0.001}$ & $\mathbf{0.968\pm0.001}$ & $\mathbf{0.892\pm0.002}$ \\
\Xhline{0.8pt}
\rowcolor{gray!10}\cellcolor{white}\multirow{-11}{*}{\rotatebox{90}{\textbf{\textsc{Beijing}}}}
& \textbf{Improve (\%)} & $\textcolor{improvteal}{\mathbf{31.9}}$ & $\textcolor{improvteal}{\mathbf{48.0}}$ & $\textcolor{improvteal}{\mathbf{30.4}}$ & $\textcolor{improvteal}{\mathbf{15.2}}$ & $\textcolor{improvteal}{\mathbf{4.6}}$ & $\textcolor{improvteal}{\mathbf{11.5}}$ & $\textcolor{improvteal}{\mathbf{15.7}}$ & $\textcolor{improvteal}{\mathbf{4.3}}$ \\
\Xhline{1pt}
\end{tabular}%
}
\end{table*}

\definecolor{improvteal}{HTML}{0E7C7B}
\definecolor{improvred}{HTML}{B5143C}

\begin{table*}[thb]
\centering
\caption{Performance of \textsc{InteractDiff} relative to trajectory-based baselines on real-world datasets. The best and second-best results are highlighted in \textbf{bold} and \underline{underlined}, respectively. Improve (\%) is the relative gain of \textsc{InteractDiff} over the best baseline (relative error reduction for RemMAE). \textsc{Markov} is deterministic and yields identical results across runs. N/A indicates undefined ordering correlations due to insufficient matched interactions.}
\label{tab:traj_baseline_real}
\footnotesize
\setlength{\tabcolsep}{4pt}
\renewcommand{\arraystretch}{1.35}
\resizebox{\textwidth}{!}{%
\begin{tabular}{l|l|cc|ccc|ccc}
\Xhline{1pt}
\multirow{2}{*}{\textbf{\textsc{Data}}} & \multirow{2}{*}{\textbf{\textsc{Model}}} & \multicolumn{2}{c|}{\textbf{\textsc{Trajectory}}}
& \multicolumn{3}{c|}{\textbf{\textsc{Strong Interactions}}}
& \multicolumn{3}{c}{\textbf{\textsc{Weak Interactions}}} \\
\cline{3-10}
&& \textbf{\textsc{TrajAcc}} & \textbf{\textsc{RemMAE}} & \textbf{\textsc{F1}} & $\boldsymbol{\tau}$ & $\boldsymbol{\rho}$ & \textbf{\textsc{F1}} & $\boldsymbol{\tau}$ & $\boldsymbol{\rho}$ \\
\hline
& \textsc{Markov} & $0.241\pm0.000$ & $1.026\pm0.000$ & $0.397\pm0.000$ & $\underline{0.566\pm0.000}$ & $\underline{0.574\pm0.000}$ & $0.099\pm0.000$ & $\underline{0.623\pm0.000}$ & $\underline{0.637\pm0.000}$ \\
& \textsc{LSTM} & $0.295\pm0.002$ & $\mathbf{0.743\pm0.002}$ & $0.468\pm0.008$ & $0.452\pm0.012$ & $0.431\pm0.021$ & $0.150\pm0.004$ & $0.357\pm0.012$ & $0.382\pm0.018$ \\
& \textsc{GRU} & $0.296\pm0.001$ & $\underline{0.746\pm0.001}$ & $0.465\pm0.004$ & $0.443\pm0.010$ & $0.420\pm0.003$ & $0.151\pm0.002$ & $0.352\pm0.018$ & $0.398\pm0.019$ \\
& \textsc{AttnLSTM} & $\underline{0.298\pm0.002}$ & $0.748\pm0.002$ & $\underline{0.472\pm0.009}$ & $0.435\pm0.013$ & $0.421\pm0.024$ & $\underline{0.154\pm0.002}$ & $0.338\pm0.002$ & $0.389\pm0.015$ \\
& \textsc{Flashback++} & $0.295\pm0.001$ & $0.746\pm0.002$ & $0.465\pm0.003$ & $0.450\pm0.008$ & $0.429\pm0.009$ & $0.149\pm0.003$ & $0.362\pm0.012$ & $0.405\pm0.028$ \\
& \textsc{THP} & $0.061\pm0.007$ & $1.035\pm0.011$ & $0.423\pm0.005$ & $0.483\pm0.012$ & $0.516\pm0.015$ & $0.136\pm0.003$ & $0.560\pm0.015$ & $0.577\pm0.011$ \\
& \textsc{DSTPP} & $0.211\pm0.009$ & $1.443\pm0.036$ & $0.414\pm0.008$ & $0.313\pm0.031$ & $0.299\pm0.011$ & $0.106\pm0.005$ & $0.330\pm0.024$ & $0.345\pm0.040$ \\
& \textsc{DiffTraj} & $0.000\pm0.000$ & $1.963\pm0.001$ & $0.001\pm0.001$ & $0.542\pm0.295$ & $0.500\pm0.001$ & $0.001\pm0.000$ & N/A & N/A \\
& \textsc{GenMove} & $0.019\pm0.000$ & $1.684\pm0.001$ & $0.154\pm0.009$ & $0.117\pm0.017$ & $0.075\pm0.033$ & $0.012\pm0.000$ & $0.296\pm0.068$ & $0.291\pm0.046$ \\
& \textbf{\textsc{InteractDiff}} & $\mathbf{0.301\pm0.002}$ & $0.766\pm0.003$ & $\mathbf{0.479\pm0.008}$ & $\mathbf{0.600\pm0.010}$ & $\mathbf{0.636\pm0.011}$ & $\mathbf{0.165\pm0.004}$ & $\mathbf{0.684\pm0.008}$ & $\mathbf{0.705\pm0.002}$ \\
\Xhline{0.8pt}
\rowcolor{gray!10}\cellcolor{white}\multirow{-11}{*}{\rotatebox{90}{\textbf{\textsc{Rome}}}}
& \textbf{Improve (\%)} & $\textcolor{improvteal}{\mathbf{0.8}}$ & \textcolor{improvred}{\textbf{$-$3.1}} & $\textcolor{improvteal}{\mathbf{1.5}}$ & $\textcolor{improvteal}{\mathbf{6.0}}$ & $\textcolor{improvteal}{\mathbf{10.8}}$ & $\textcolor{improvteal}{\mathbf{6.9}}$ & $\textcolor{improvteal}{\mathbf{9.7}}$ & $\textcolor{improvteal}{\mathbf{10.6}}$ \\
\Xhline{0.8pt}
& \textsc{Markov} & $0.022\pm0.000$ & $1.901\pm0.000$ & $0.137\pm0.000$ & $\underline{0.759\pm0.000}$ & $0.708\pm0.000$ & $0.099\pm0.000$ & $\underline{0.571\pm0.000}$ & $0.645\pm0.000$ \\
& \textsc{LSTM} & $0.098\pm0.001$ & $\underline{1.408\pm0.009}$ & $\underline{0.213\pm0.007}$ & $0.531\pm0.017$ & $0.599\pm0.010$ & $0.137\pm0.005$ & $0.450\pm0.034$ & $0.527\pm0.076$ \\
& \textsc{GRU} & $0.098\pm0.001$ & $1.427\pm0.029$ & $\underline{0.213\pm0.008}$ & $0.557\pm0.040$ & $0.590\pm0.023$ & $\underline{0.137\pm0.014}$ & $0.382\pm0.155$ & $0.536\pm0.003$ \\
& \textsc{AttnLSTM} & $0.097\pm0.002$ & $1.437\pm0.040$ & $0.204\pm0.013$ & $0.606\pm0.010$ & $0.677\pm0.015$ & $0.136\pm0.008$ & $0.359\pm0.074$ & $0.544\pm0.053$ \\
& \textsc{Flashback++} & $\underline{0.100\pm0.001}$ & $1.438\pm0.033$ & $0.211\pm0.004$ & $0.540\pm0.045$ & $0.592\pm0.108$ & $0.130\pm0.015$ & $0.427\pm0.038$ & $0.510\pm0.045$ \\
& \textsc{THP} & $0.002\pm0.001$ & $1.704\pm0.019$ & $0.177\pm0.008$ & $0.684\pm0.028$ & $\underline{0.728\pm0.026}$ & $0.118\pm0.002$ & $0.518\pm0.058$ & $\underline{0.694\pm0.000}$ \\
& \textsc{DSTPP} & $0.058\pm0.005$ & $2.452\pm0.275$ & $0.127\pm0.023$ & $0.345\pm0.083$ & $0.292\pm0.115$ & $0.062\pm0.013$ & $0.236\pm0.061$ & $0.225\pm0.044$ \\
& \textsc{DiffTraj} & $0.000\pm0.000$ & $2.232\pm0.001$ & $0.001\pm0.001$ & N/A & N/A & $0.001\pm0.000$ & N/A & N/A \\
& \textsc{GenMove} & $0.000\pm0.000$ & $2.157\pm0.013$ & $0.020\pm0.009$ & $0.201\pm0.038$ & $0.168\pm0.034$ & $0.004\pm0.001$ & N/A & N/A \\
& \textbf{\textsc{InteractDiff}} & $\mathbf{0.103\pm0.001}$ & $\mathbf{1.405\pm0.032}$ & $\mathbf{0.247\pm0.009}$ & $\mathbf{0.792\pm0.027}$ & $\mathbf{0.775\pm0.061}$ & $\mathbf{0.159\pm0.005}$ & $\mathbf{0.599\pm0.042}$ & $\mathbf{0.755\pm0.029}$ \\
\Xhline{0.8pt}
\rowcolor{gray!10}\cellcolor{white}\multirow{-11}{*}{\rotatebox{90}{\textbf{\textsc{Porto}}}}
& \textbf{Improve (\%)} & $\textcolor{improvteal}{\mathbf{3.4}}$ & $\textcolor{improvteal}{\mathbf{0.2}}$ & $\textcolor{improvteal}{\mathbf{16.1}}$ & $\textcolor{improvteal}{\mathbf{4.3}}$ & $\textcolor{improvteal}{\mathbf{6.5}}$ & $\textcolor{improvteal}{\mathbf{16.0}}$ & $\textcolor{improvteal}{\mathbf{5.0}}$ & $\textcolor{improvteal}{\mathbf{8.8}}$ \\
\Xhline{1pt}
\end{tabular}%
}
\end{table*}

\subsubsection{Experimental Results and Discussion}
\paragraph{Model Performance (Q1)}
Table~\ref{tab:traj_baseline_sim} compares \textsc{InteractDiff} with trajectory-based baselines on the three synthetic datasets. \textsc{InteractDiff} consistently achieves the best trajectory prediction, improving trajectory accuracy by 29.1--31.9\% and reducing remaining-dwell MAE by 44.3--48.0\% over the strongest baselines. These improvements translate into \textsc{strong} interaction prediction, with F1 gains of 29.0--40.5\% and 11.0--13.4\% for \textsc{strong} and \textsc{weak} interactions, respectively. The model also achieves the highest ordering correlations across all three datasets.

\smallskip\noindent
We further evaluate \textsc{InteractDiff} on the real-world Rome and Porto datasets, as shown in Table~\ref{tab:traj_baseline_real}. \textsc{InteractDiff} achieves the best trajectory accuracy, interaction F1, and ordering correlations on both datasets. Compared with the strongest baselines, the improvements are more modest for trajectory accuracy. The gains are more pronounced for interaction prediction, particularly on Porto, where \textsc{strong} and \textsc{weak} interaction F1 improve by 16.1\% and 16.0\%, respectively. However, remaining-dwell prediction shows mixed results, with a slight improvement on Porto but higher error on Rome. Overall, these results demonstrate the effectiveness of our approach.

\smallskip\noindent
We additionally evaluate temporal link prediction baselines, which directly forecast future interactions without generating individual mobility trajectories. Because these methods must score every candidate agent pair at every future time step, evaluating them on the full population is computationally prohibitive. We therefore evaluate them on 30 sampled agents paired with all other agents on the ATL Metro dataset, yielding 125.7M edge decisions per interaction type. Note even in this reduced setting, TGN runs out of memory (OOM) for weak interactions. Since these methods predict edges without locations, we report pair-level metrics. Although location information could in principle be incorporated into temporal graphs, for example as edge attributes or location-specific nodes, doing so would require substantial modifications to the model architectures or non-trivial data engineering, and the resulting models would no longer correspond to the original baselines. We thus evaluate them as originally designed.
Table~\ref{tab:link_baselines} reports the results. All temporal link prediction baselines achieve very high recall but substantially lower precision than \textsc{InteractDiff}, indicating that they tend to over-predict future interactions. \textsc{EdgeBank}, which predicts future interactions from previously observed ones, is the strongest among them. Compared with the best baseline for each metric, \textsc{InteractDiff} improves F1 by 21.8\% and 11.9\% and Kendall's $\tau$ by 47.4\% and 32.5\% for strong and weak interactions, respectively, at the cost of slightly lower recall (4.3\% and 5.4\%). These results indicate that deriving interactions from predicted trajectories, which requires agents to be predicted at the same location and time, effectively avoids the over-prediction of direct edge scoring.

\begin{table*}[thb]
\centering
\caption{Performance of \textsc{InteractDiff} relative to temporal link prediction baselines on the \textsc{ATL Metro} dataset. Best and second-best results are in \textbf{bold} and \underline{underlined}, respectively. OOM indicates out-of-memory.}
\label{tab:link_baselines}
\small
\setlength{\tabcolsep}{2.2pt}
\renewcommand{\arraystretch}{1.15}
\begin{tabularx}{\textwidth}{l *{10}{>{\centering\arraybackslash}X}}
\toprule
& \multicolumn{5}{c}{\textbf{\textsc{Strong Interactions}}}
& \multicolumn{5}{c}{\textbf{\textsc{Weak Interactions}}} \\
\cmidrule(lr){2-6} \cmidrule(lr){7-11}
\textbf{\textsc{Model}}
  & \textbf{Prec.} & \textbf{Rec.} & \textbf{F1} & $\boldsymbol{\tau}$ & $\boldsymbol{\rho}$
  & \textbf{Prec.} & \textbf{Rec.} & \textbf{F1} & $\boldsymbol{\tau}$ & $\boldsymbol{\rho}$ \\
\midrule
\textsc{EdgeBank}
  & $\underline{0.641}$ & $0.957$ & $\underline{0.768}$ & $\underline{0.664}$ & $\underline{0.769}$
  & $\underline{0.731}$ & $\underline{0.972}$ & $\underline{0.835}$ & $\underline{0.723}$ & $\underline{0.788}$ \\
\textsc{TGN}
  & $0.017$ & $\underline{0.977}$ & $0.033$ & $0.641$ & $0.652$
  & $\text{OOM}$ & $\text{OOM}$ & $\text{OOM}$ & $\text{OOM}$ & $\text{OOM}$ \\
\textsc{DyGFormer}
  & $0.099$ & $\mathbf{0.981}$ & $0.180$ & $0.372$ & $0.385$
  & $0.154$ & $\mathbf{0.985}$ & $0.267$ & $0.314$ & $0.418$ \\
\textbf{\textsc{InteractDiff}}
  & $\mathbf{0.931}$ & $0.939$ & $\mathbf{0.935}$ & $\mathbf{0.979}$ & $\mathbf{0.882}$
  & $\mathbf{0.937}$ & $0.932$ & $\mathbf{0.934}$ & $\mathbf{0.958}$ & $\mathbf{0.887}$ \\
\midrule
\rowcolor{gray!10}\textbf{Improve (\%)}
  & $\textcolor{improvteal}{\mathbf{+45.2}}$ & $\textcolor{improvred}{\mathbf{-4.3}}$ & $\textcolor{improvteal}{\mathbf{+21.8}}$ & $\textcolor{improvteal}{\mathbf{+47.4}}$ & $\textcolor{improvteal}{\mathbf{+14.7}}$
  & $\textcolor{improvteal}{\mathbf{+28.2}}$ & $\textcolor{improvred}{\mathbf{-5.4}}$ & $\textcolor{improvteal}{\mathbf{+11.9}}$ & $\textcolor{improvteal}{\mathbf{+32.5}}$ & $\textcolor{improvteal}{\mathbf{+12.6}}$ \\
\bottomrule
\end{tabularx}
\end{table*}

\paragraph{Ablation Study (Q2)}
We conduct ablation studies to examine the contributions of temporal feature embeddings, causal self-attention and the event-level diffusion decoder. For the diffusion, we replace the diffusion component with a comparable autoregressive model~\cite{vaswani2017attention}, keeping everything else unchanged, to isolate the benefit of diffusion. Table~\ref{tab:ablation} presents the results. 

\smallskip\noindent
Removing temporal feature embeddings reduces trajectory accuracy by 17.4\% and \textsc{strong} and \textsc{weak} interaction F1 by 11.0\% and 10.9\%, respectively. Ordering correlations decline more substantially, with Kendall's $\tau$ decreasing by 17.6\% and 21.3\% for \textsc{strong} and \textsc{weak} interactions. This confirms that anchor-time information is important for forecasting future mobility and interactions, since agents may follow different movement and dwell patterns at different times of day and days of the week.
%
Removing causal self-attention degrades performance. This result supports the use of causal self-attention in the denoising decoder. Mobility events are temporally ordered. Without the causal self- attention mask, each future slot can attend freely to all other future slots during denoising, including later slots that are themselves corrupted or uncertain. This weakens the temporal ordering constraint and can lead to less consistent future event sequences, which in turn affects the derived interaction predictions and their ordering.

\smallskip\noindent
To isolate the contribution of event-level diffusion, we replace the masked diffusion decoder with an autoregressive (AR) decoder within the same architecture. The AR variant shares the history encoder, event and temporal embeddings, causal self-attention, prediction heads and loss weights with \textsc{InteractDiff}, and uses identical optimization settings. The key difference lies in how future events are modeled and generated. During training, the AR variant predicts each future event conditioned on preceding ground-truth events through teacher forcing. During inference, it generates future events greedily from left to right, feeding each predicted event back into the model to predict the next event. As shown in Table~\ref{tab:ablation}, replacing diffusion with AR decoding degrades trajectory forecasting, interaction prediction, and interaction ordering, demonstrating the importance of the diffusion design. We hypothesize that this performance gap partly arises from differences in how the two decoders handle prediction errors. The AR decoder is trained with ground-truth prefixes but relies on its own predictions during inference. An incorrect destination cell may affect subsequent location predictions, while an error in dwell duration can shift the timing of later events, potentially affecting the interactions derived from them and their temporal order. In contrast, masked diffusion is trained to reconstruct events from partially masked sequences under varying masking ratios. During inference, it iteratively reveals future event slots based on prediction confidence rather than following a fixed left-to-right order, potentially reducing its dependence on early error predictions.

\providecolor{improvteal}{HTML}{0E7C7B}
\begin{table}[t]
\centering
\caption{Ablation study of \textsc{InteractDiff} on the \textsc{ATL Metro} dataset. The best results are in \textbf{bold}.}
\label{tab:ablation}
\small
\setlength{\tabcolsep}{3.5pt}
\renewcommand{\arraystretch}{1.15}
\resizebox{\linewidth}{!}{%
\begin{tabular}{lccccccc}
\toprule
\multirow{2}{*}{\textbf{Model}}
& \multirow{2}{*}{\textbf{TrajAcc}}
& \multicolumn{3}{c}{\textbf{\textsc{Strong}}}
& \multicolumn{3}{c}{\textbf{\textsc{Weak}}} \\
\cmidrule(lr){3-5}
\cmidrule(lr){6-8}
& & \textbf{F1} & $\boldsymbol{\tau}$ & $\boldsymbol{\rho}$ & \textbf{F1} & $\boldsymbol{\tau}$ & $\boldsymbol{\rho}$ \\
\midrule
Full \textsc{InteractDiff}
& $\mathbf{0.760\pm0.002}$
& $\mathbf{0.935\pm0.002}$
& $\mathbf{0.979\pm0.001}$
& $\mathbf{0.882\pm0.005}$
& $\mathbf{0.934\pm0.000}$
& $\mathbf{0.958\pm0.001}$
& $\mathbf{0.887\pm0.005}$ \\
\midrule
w/o temporal feat.
& $0.627\pm0.001$
& $0.832\pm0.003$
& $0.807\pm0.006$
& $0.723\pm0.006$
& $0.832\pm0.001$
& $0.754\pm0.004$
& $0.718\pm0.002$ \\
\rowcolor{gray!10}\textbf{Change (\%)}
& $\textcolor{improvred}{\mathbf{-17.4}}$
& $\textcolor{improvred}{\mathbf{-11.0}}$
& $\textcolor{improvred}{\mathbf{-17.6}}$
& $\textcolor{improvred}{\mathbf{-18.0}}$
& $\textcolor{improvred}{\mathbf{-10.9}}$
& $\textcolor{improvred}{\mathbf{-21.3}}$
& $\textcolor{improvred}{\mathbf{-19.0}}$ \\
\addlinespace[3pt]
w/o causal s-attn
& $0.601\pm0.008$
& $0.736\pm0.022$
& $0.964\pm0.002$
& $0.872\pm0.002$
& $0.844\pm0.008$
& $0.942\pm0.003$
& $0.874\pm0.001$ \\
\rowcolor{gray!10}\textbf{Change (\%)}
& $\textcolor{improvred}{\mathbf{-20.8}}$
& $\textcolor{improvred}{\mathbf{-21.3}}$
& $\textcolor{improvred}{\mathbf{-1.5}}$
& $\textcolor{improvred}{\mathbf{-1.1}}$
& $\textcolor{improvred}{\mathbf{-9.7}}$
& $\textcolor{improvred}{\mathbf{-1.7}}$
& $\textcolor{improvred}{\mathbf{-1.5}}$ \\
\addlinespace[3pt]
Autoregressive decoder
& $0.695\pm0.006$
& $0.877\pm0.005$
& $0.899\pm0.005$
& $0.820\pm0.015$
& $0.896\pm0.002$
& $0.887\pm0.002$
& $0.832\pm0.015$ \\
\rowcolor{gray!10}\textbf{Change (\%)}
& $\textcolor{improvred}{\mathbf{-8.6}}$
& $\textcolor{improvred}{\mathbf{-6.2}}$
& $\textcolor{improvred}{\mathbf{-8.2}}$
& $\textcolor{improvred}{\mathbf{-7.0}}$
& $\textcolor{improvred}{\mathbf{-4.1}}$
& $\textcolor{improvred}{\mathbf{-7.4}}$
& $\textcolor{improvred}{\mathbf{-6.2}}$ \\
\bottomrule
\end{tabular}}
\end{table}

\paragraph{Sensitivity Analysis (Q3)}
We conduct sensitivity analyses on post-processing temporal overlap threshold, model-related prediction horizon and lookback window, and preprocessing spatial granularity.

\begin{figure}[t]
    \centering
    \includegraphics[width=1\columnwidth]{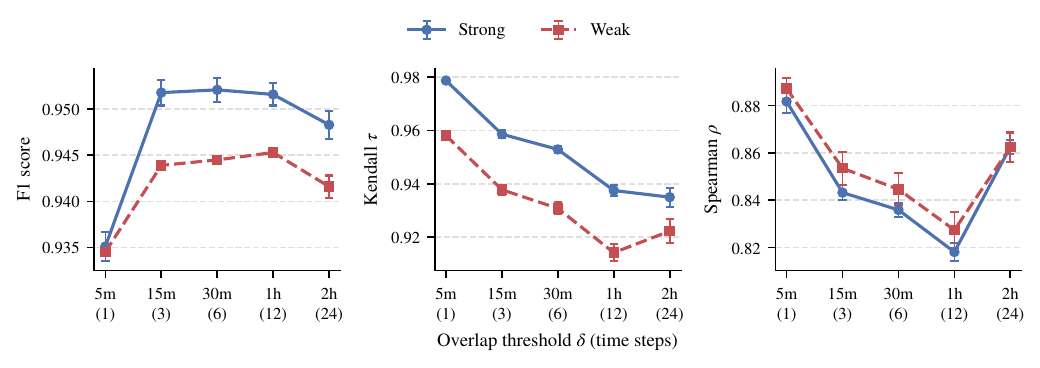}
    \caption{Sensitivity analysis of \textsc{Strong} and \textsc{Weak} configurations with respect to the temporal-overlap threshold.}
    \label{fig:sensitivity_overlap}
\end{figure}

\smallskip\noindent\textbf{Temporal Overlap Threshold $\delta$.} 
We examine the sensitivity of \textsc{InteractDiff} to the minimum temporal-overlap threshold $\delta$ used to define an interaction. A larger threshold requires agents to satisfy the corresponding spatial interaction condition for a longer duration. Figure~\ref{fig:sensitivity_overlap} shows the results for \textsc{strong} and \textsc{weak} interactions.
As $\delta$ increases, interaction F1 initially improves, then stabilizes and slightly declines at larger thresholds. In contrast, Kendall's $\tau$ generally decreases, while Spearman's $\rho$ declines until the one-hour threshold before partially recovering at two hours. These results suggest that excluding short-duration interactions can improve interaction detection, but does not necessarily benefit temporal ordering. In particular, longer overlap requirements change the set of evaluated interactions, potentially excluding brief contacts while retaining interactions whose relative ordering remains challenging to predict.

\begin{figure}[thb!]
    \centering
    \includegraphics[width=1\columnwidth]{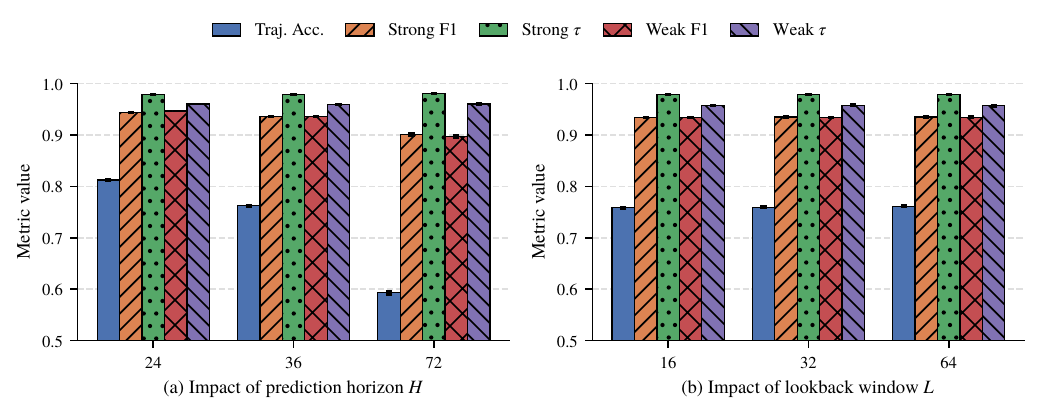}
    \caption{Sensitivity analysis on (a) impact of the prediction
horizon $H$; (b) impact of the lookback window $L$.}
    \label{fig:sensitivity_H&L}
\end{figure}

\smallskip\noindent\textbf{Prediction Horizon $H$ and Lookback Window $L$.}
We further examine the sensitivity of \textsc{InteractDiff} to the prediction horizon $H$ and lookback window $L$, as shown in Figure~\ref{fig:sensitivity_H&L}. We vary $H \in \{24,36,72\}$ time steps, corresponding to 2, 3, and 6 hours, respectively. As the prediction horizon increases, trajectory accuracy decreases substantially, reflecting the increasing difficulty of predicting longer future sequences. Interaction F1 also declines, but to a lesser extent, while Kendall's $\tau$ remains nearly unchanged for both \textsc{strong} and \textsc{weak} interactions. These results suggest that although longer horizons make exact trajectory and interaction prediction more challenging, \textsc{InteractDiff} largely preserves the relative ordering of correctly matched interactions.
In contrast, varying the lookback window $L \in \{16,32,64\}$ historical events has only a minor effect on performance across all metrics. This suggests that the model captures most of the useful historical information from relatively short event sequences, with limited additional benefits from longer lookback windows. We observe a similar pattern for EdgeBank, where longer historical memory is not necessarily beneficial and may introduce outdated interaction signals.

\smallskip\noindent\textbf{Spatial Granularity --- Depth $D$ and Capacity $\beta$.}
We evaluate the sensitivity of \textsc{InteractDiff} to spatial granularity by varying the maximum quadtree depth $D$ and leaf capacity $\beta$. In addition to the default configuration $(D=14,\beta=4)$, we consider a coarser partition $(D=13,\beta=4)$ and a finer partition $(D=14,\beta=2)$. For each configuration, we regenerate the cell trajectories and interaction labels and retrain the model from scratch under the same experimental settings.
Table~\ref{tab:sensitivity_quadtree} shows that trajectory accuracy and remaining-dwell MAE remain relatively stable across spatial configurations. The coarser setting slightly reduces interaction F1, with mixed effects on ordering correlations. In contrast, the finer partition reduces \textsc{strong} interaction F1 from 0.935 to 0.879, while largely preserving \textsc{weak} interaction F1. However, it improves ordering correlations for both interaction types, particularly for \textsc{strong} interactions, whose Kendall's $\tau$ increases from 0.979 to 0.994 and Spearman's $\rho$ from 0.882 to 0.925. These results suggest that finer spatial partitions can improve the ordering of correctly matched interactions, but may make interaction recovery more challenging.

\begin{table*}[t]
\centering
\caption{Sensitivity analysis of spatial granularity on the \textsc{ATL Metro} dataset.}
\label{tab:sensitivity_quadtree}
\scriptsize
\setlength{\tabcolsep}{2pt}
\renewcommand{\arraystretch}{1.2}
\begin{tabularx}{\textwidth}{l r c c c c c c c c c c c}
\toprule
\multicolumn{3}{c}{\textbf{Quadtree Config.}}
& \multicolumn{2}{c}{\textbf{Trajectory Pred.}}
& \multicolumn{4}{c}{\textbf{\textsc{Strong} Interactions}}
& \multicolumn{4}{c}{\textbf{\textsc{Weak} Interactions}} \\
\cmidrule(lr){1-3} \cmidrule(lr){4-5} \cmidrule(lr){6-9} \cmidrule(lr){10-13}
\textbf{Params} & \textbf{\#Cells} & \textbf{Finest W}
& \textbf{TrajAcc} & \textbf{RemMAE}
& \textbf{\#Edges} & \textbf{F1} & $\boldsymbol{\tau}$ & $\boldsymbol{\rho}$
& \textbf{\#Edges} & \textbf{F1} & $\boldsymbol{\tau}$ & $\boldsymbol{\rho}$ \\
\midrule
$D$=14, $\beta$=4 & 18,485 & 1.62\,m & $0.760\pm0.002$ & $1.690\pm0.023$ & 4.18M & $0.935\pm0.002$ & $0.979\pm0.001$ & $0.882\pm0.005$ & 7.77M & $0.934\pm0.000$ & $0.958\pm0.001$ & $0.887\pm0.005$ \\
$D$=13, $\beta$=4 & 14,552 & 3.25\,m & $0.757\pm0.007$ & $1.692\pm0.011$ & 4.33M & $0.913\pm0.002$ & $0.978\pm0.000$ & $0.889\pm0.007$ & 8.17M & $0.905\pm0.003$ & $0.955\pm0.000$ & $0.893\pm0.004$ \\
$D$=14, $\beta$=2 & 26,334 & 1.62\,m & $0.760\pm0.003$ & $1.670\pm0.015$ & 1.08M & $0.879\pm0.003$ & $0.994\pm0.000$ & $0.925\pm0.004$ & 4.49M & $0.933\pm0.002$ & $0.971\pm0.001$ & $0.895\pm0.006$ \\
\bottomrule
\end{tabularx}
\end{table*}

\paragraph{Generalization to Held-Out Agents (Q4).}
Generalizing to held-out agents is particularly challenging because individuals exhibit distinct mobility patterns, including their home and workplace locations, daily routines, and travel preferences, none of which are observed for these agents during training. The model must therefore infer their future mobility from limited lookback-window histories without relying on previously learned agent-specific patterns.
We evaluate \textsc{InteractDiff} on heldout agents using one synthetic SFCO dataset and one real-world Rome dataset. Table~\ref{tab:heldout_sfco_rome} shows that our method performs best on most metrics. Specifically, \textsc{InteractDiff} achieves the highest trajectory accuracy and \textsc{strong} interaction F1 on both datasets, improving over the strongest baselines by 4.4\% and 10.3\% on SFCO, and 1.2\% and 1.3\% on Rome, respectively. It also achieves the highest ordering correlations for \textsc{strong} interactions on both datasets, suggesting that the learned spatio-temporal patterns can transfer to previously unseen agents. However, the improvements are less consistent for remaining-dwell prediction and \textsc{weak} interactions. Overall, these results demonstrate the potential of \textsc{InteractDiff} to generalize beyond the agents observed during training.

\definecolor{improvteal}{HTML}{0E7C7B}
\definecolor{improvred}{HTML}{B5143C}

\begin{table*}[t]
\centering
\caption{Generalization to held-out agents on the simulated SFCO and real-world Rome datasets. Held-out agents are excluded from training and evaluated on the test period only. Best and second-best results are shown in \textbf{bold} and \underline{underlined}, respectively. Improve (\%) is the relative gain of \textsc{InteractDiff} over the best baseline (relative error reduction for RemMAE). \textsc{Markov} is deterministic and yields identical results across runs. N/A indicates undefined ordering correlations due to insufficient matched interactions.}
\label{tab:heldout_sfco_rome}
\footnotesize
\setlength{\tabcolsep}{4pt}
\renewcommand{\arraystretch}{1.35}
\resizebox{\textwidth}{!}{%
\begin{tabular}{l|l|cc|ccc|ccc}
\Xhline{0.9pt}
\multirow{2}{*}{\textbf{\textsc{Data}}} & \multirow{2}{*}{\textbf{\textsc{Model}}} & \multicolumn{2}{c|}{\textbf{\textsc{Trajectory}}}
& \multicolumn{3}{c|}{\textbf{\textsc{Strong Interactions}}}
& \multicolumn{3}{c}{\textbf{\textsc{Weak Interactions}}} \\
\cline{3-10}
&& \textbf{\textsc{TrajAcc}} & \textbf{\textsc{RemMAE}} & \textbf{\textsc{F1}} & $\boldsymbol{\tau}$ & $\boldsymbol{\rho}$ & \textbf{\textsc{F1}} & $\boldsymbol{\tau}$ & $\boldsymbol{\rho}$ \\
\hline
& \textsc{Markov} & $0.407\pm0.000$ & $19.624\pm0.000$ & $0.230\pm0.000$ & $0.272\pm0.000$ & $0.448\pm0.000$ & $0.530\pm0.000$ & $0.223\pm0.000$ & $\underline{0.484\pm0.000}$ \\
& \textsc{LSTM} & $0.477\pm0.007$ & $\underline{5.778\pm0.198}$ & $0.106\pm0.007$ & $0.257\pm0.018$ & $\underline{0.454\pm0.030}$ & $\underline{0.689\pm0.014}$ & $\underline{0.353\pm0.054}$ & $0.463\pm0.050$ \\
& \textsc{GRU} & $0.461\pm0.016$ & $6.084\pm0.209$ & $0.111\pm0.014$ & $0.264\pm0.019$ & $0.414\pm0.050$ & $0.671\pm0.002$ & $0.313\pm0.041$ & $0.426\pm0.065$ \\
& \textsc{AttnLSTM} & $\underline{0.482\pm0.004}$ & $\mathbf{5.694\pm0.139}$ & $0.119\pm0.005$ & $0.270\pm0.043$ & $0.406\pm0.045$ & $\mathbf{0.695\pm0.004}$ & $0.347\pm0.010$ & $0.456\pm0.034$ \\
& \textsc{Flashback++} & $0.454\pm0.014$ & $6.032\pm0.392$ & $0.111\pm0.015$ & $0.287\pm0.022$ & $0.404\pm0.046$ & $0.671\pm0.023$ & $0.339\pm0.027$ & $0.426\pm0.032$ \\
& \textsc{THP} & $0.014\pm0.001$ & $18.691\pm0.398$ & $0.046\pm0.010$ & $0.075\pm0.009$ & $0.148\pm0.071$ & $0.134\pm0.021$ & $0.042\pm0.029$ & $0.096\pm0.020$ \\
& \textsc{DSTPP} & $0.324\pm0.068$ & $7.932\pm0.203$ & $\underline{0.498\pm0.030}$ & $0.151\pm0.005$ & $0.198\pm0.041$ & $0.560\pm0.023$ & $0.159\pm0.041$ & $0.232\pm0.031$ \\
& \textsc{DiffTraj} & $0.093\pm0.010$ & $20.387\pm0.480$ & $0.107\pm0.012$ & $0.247\pm0.056$ & $0.264\pm0.024$ & $0.125\pm0.029$ & $0.102\pm0.085$ & $0.134\pm0.070$ \\
& \textsc{GenMove} & $0.153\pm0.054$ & $15.310\pm2.002$ & $0.414\pm0.070$ & $\underline{0.303\pm0.013}$ & $0.311\pm0.065$ & $0.642\pm0.050$ & $0.278\pm0.008$ & $0.311\pm0.034$ \\
& \textbf{\textsc{InteractDiff}} & $\mathbf{0.503\pm0.012}$ & $7.124\pm0.517$ & $\mathbf{0.550\pm0.014}$ & $\mathbf{0.325\pm0.074}$ & $\mathbf{0.476\pm0.048}$ & $0.678\pm0.010$ & $\mathbf{0.371\pm0.049}$ & $\mathbf{0.488\pm0.035}$ \\
\Xhline{0.8pt}
\rowcolor{gray!10}\cellcolor{white}\multirow{-11}{*}{\rotatebox{90}{\textbf{\textsc{SFCO}}}}
& \textbf{Improve (\%)} & $\textcolor{improvteal}{\mathbf{4.4}}$ & \textcolor{improvred}{\textbf{$-$25.1}} & $\textcolor{improvteal}{\mathbf{10.3}}$ & $\textcolor{improvteal}{\mathbf{7.2}}$ & $\textcolor{improvteal}{\mathbf{4.8}}$ & \textcolor{improvred}{\textbf{$-$2.4}} & $\textcolor{improvteal}{\mathbf{5.2}}$ & $\textcolor{improvteal}{\mathbf{1.0}}$ \\
\Xhline{0.8pt}
& \textsc{Markov} & $0.240\pm0.000$ & $1.008\pm0.000$ & $0.425\pm0.000$ & $\underline{0.613\pm0.000}$ & $\underline{0.581\pm0.000}$ & $0.072\pm0.000$ & $\mathbf{0.725\pm0.000}$ & $\underline{0.690\pm0.000}$ \\
& \textsc{LSTM} & $0.285\pm0.002$ & $\mathbf{0.776\pm0.003}$ & $0.488\pm0.008$ & $0.454\pm0.012$ & $0.435\pm0.020$ & $0.127\pm0.010$ & $0.329\pm0.113$ & $0.410\pm0.090$ \\
& \textsc{GRU} & $0.286\pm0.001$ & $\underline{0.778\pm0.004}$ & $0.488\pm0.008$ & $0.481\pm0.031$ & $0.463\pm0.004$ & $0.127\pm0.001$ & $0.304\pm0.055$ & $0.393\pm0.055$ \\
& \textsc{AttnLSTM} & $\underline{0.288\pm0.002}$ & $0.782\pm0.004$ & $\underline{0.489\pm0.007}$ & $0.466\pm0.005$ & $0.471\pm0.015$ & $\underline{0.134\pm0.007}$ & $0.372\pm0.055$ & $0.410\pm0.058$ \\
& \textsc{Flashback++} & $0.286\pm0.002$ & $0.778\pm0.003$ & $0.482\pm0.001$ & $0.483\pm0.023$ & $0.458\pm0.017$ & $0.125\pm0.007$ & $0.368\pm0.170$ & $0.438\pm0.124$ \\
& \textsc{THP} & $0.060\pm0.010$ & $1.065\pm0.017$ & $0.444\pm0.002$ & $0.510\pm0.007$ & $0.482\pm0.033$ & $0.119\pm0.005$ & $\underline{0.614\pm0.026}$ & $0.612\pm0.022$ \\
& \textsc{DSTPP} & $0.201\pm0.010$ & $1.489\pm0.026$ & $0.428\pm0.029$ & $0.451\pm0.089$ & $0.325\pm0.029$ & $0.093\pm0.002$ & $0.261\pm0.105$ & $0.400\pm0.080$ \\
& \textsc{DiffTraj} & $0.000\pm0.000$ & $1.937\pm0.002$ & $0.001\pm0.001$ & N/A & N/A & $0.000\pm0.001$ & N/A & N/A \\
& \textsc{GenMove} & $0.018\pm0.002$ & $1.670\pm0.008$ & $0.184\pm0.020$ & $0.109\pm0.116$ & $0.025\pm0.235$ & $0.008\pm0.002$ & N/A & N/A \\
& \textbf{\textsc{InteractDiff}} & $\mathbf{0.291\pm0.001}$ & $0.808\pm0.006$ & $\mathbf{0.496\pm0.010}$ & $\mathbf{0.649\pm0.032}$ & $\mathbf{0.618\pm0.008}$ & $\mathbf{0.143\pm0.002}$ & $0.601\pm0.028$ & $\mathbf{0.700\pm0.049}$ \\
\Xhline{0.8pt}
\rowcolor{gray!10}\cellcolor{white}\multirow{-11}{*}{\rotatebox{90}{\textbf{\textsc{Rome}}}}
& \textbf{Improve (\%)} & $\textcolor{improvteal}{\mathbf{1.2}}$ & \textcolor{improvred}{\textbf{$-$4.1}} & $\textcolor{improvteal}{\mathbf{1.3}}$ & $\textcolor{improvteal}{\mathbf{6.0}}$ & $\textcolor{improvteal}{\mathbf{6.4}}$ & $\textcolor{improvteal}{\mathbf{7.0}}$ & \textcolor{improvred}{\textbf{$-$17.1}} & $\textcolor{improvteal}{\mathbf{1.5}}$ \\
\Xhline{0.9pt}
\end{tabular}%
}
\end{table*}


\subsection{Evaluation of \textsc{InteractDiff++}: Probabilistic ST-IOP}
\label{subsec:Evaluate_InteractDiff++}
This subsection introduces the evaluation metrics used in \textsc{InteractDiff++}, followed by experimental results and discussion on the reachability constraint, multi-path mobility and interaction coverage, and probabilistic interaction occurrence and order.

\subsubsection{Evaluation Metrics}

\smallskip\noindent\textbf{Multi-Path Coverage Metrics.}
\textsc{InteractDiff++} retains multiple alternative future paths for each agent. We first evaluate whether these paths contain the ground-truth future.
For each evaluated agent-anchor instance $(u,t)\in\mathcal{S}$, let $\{\hat{X}_{u,\xi}^{t+1:t+H}\}_{\xi=1}^{\Xi_{u,t}}$ denote the dense trajectories reconstructed from the retained paths, where $\Xi_{u,t}\leq\Xi$. Best-of-$\Xi$ trajectory accuracy (\textbf{TrajAcc@$\Xi$}$[\uparrow]$) is defined as
\begin{equation*}
    \mathrm{TrajAcc@\Xi}
    =
    \frac{1}{|\mathcal{S}|}
    \sum_{(u,t)\in\mathcal{S}}
    \mathbb{I}
    \left[
        \exists\,\xi\in\{1,\ldots,\Xi_{u,t}\}:
        \hat{X}_{u,\xi}^{t+1:t+H}
        =
        X_u^{t+1:t+H}
    \right].
\end{equation*}
An instance is covered when at least one retained path matches the ground-truth cell sequence at all $H$ steps. This metric measures whether the correct future is among the candidates, rather than whether it is the highest-ranked prediction.

\smallskip\noindent\textbf{Interaction Coverage.}
Interaction metrics are evaluated over mobility scenarios, where each scenario represents a joint future constructed by selecting one retained path per agent.
We first examine whether the scenarios recover ground-truth interactions at individual future time steps.
Each interaction observation is identified by its agent pair, time step and spatial cell.
For forecasting window $w$, let $\mathcal{I}_w$ denote the ground-truth interaction set and $\mathcal{I}_w^{(m)}$ the corresponding set generated by scenario $m$.
Interaction coverage (\textbf{IntCov@R}$[\uparrow]$) is defined as
\begin{equation*}
    \mathrm{IntCov@R}
    =
    \frac{
        \sum_{w\in\mathcal{W}}
        \left|
        \mathcal{I}_w
        \cap
        \left(
        \bigcup_{m=1}^{R}\mathcal{I}_w^{(m)}
        \right)
        \right|
    }{
        \sum_{w\in\mathcal{W}}
        |\mathcal{I}_w|
    },
\end{equation*}
where $\mathcal{W}$ denotes the evaluated forecasting windows. This metric measures the fraction of ground-truth interaction observations recovered at the correct time steps by at least one scenario. \textsc{Strong} and \textsc{weak} interactions are evaluated separately.

\smallskip\noindent\textbf{Interaction-Order Coverage.}
For interaction ordering, we consider distinct continuous interactions rather than individual time-step observations.
Consecutive time steps involving the same agent pair and quadtree cells are treated as one continuous interaction episode, whose start time determines its temporal order. 
Predicted and ground-truth continuous interactions are matched using the same one-to-one temporal-overlap procedure defined for deterministic interaction ordering. OrderCov@R measures whether each ground-truth interaction pair is jointly matched in at least one scenario, regardless of whether its predicted relative order is correct.
Let $\mathcal{M}_w^{(m)}$ denote the set of ground-truth interactions matched in scenario $m$, and let $\mathcal{O}_w$ contain all distinct pairs of ground-truth interactions of the same type in window $w$
Interaction-order coverage (\textbf{OrderCov@R}$[\uparrow]$) is defined as
\begin{equation*}
    \mathrm{OrderCov@R}
    =
    \frac{
        \sum_{w\in\mathcal{W}}
        \sum_{(I_i,I_j)\in\mathcal{O}_w}
        \mathbb{I}\left[
            \exists\,m:
            I_i,I_j\in\mathcal{M}_w^{(m)}
        \right]
    }{
        \sum_{w\in\mathcal{W}}
        |\mathcal{O}_w|
    }.
\end{equation*}
This metric measures the fraction of ground-truth interaction pairs for which both interactions are matched in at least one scenario, allowing their relative order to be estimated. It does not assess ordering correctness.

\smallskip\noindent\textbf{Probabilistic Prediction Quality.}
We evaluate interaction-occurrence and ordering probabilities using the Brier score (\textbf{Brier}$[\downarrow]$). Coverage measures whether the constructed scenarios capture the ground-truth interactions or ordering pairs, whereas the Brier score measures the accuracy of their predicted probabilities.
For each interaction observation, its occurrence probability is estimated as the fraction of scenarios containing that observation.
The evaluated occurrence candidates comprise the union of ground-truth and scenario-generated observations within each forecasting window.
For ordering, we evaluate ground-truth interaction pairs that are jointly matched in at least one sampled scenario. Each pair is assigned a fixed orientation, independent of its chronological order. The estimated ordering probability is the fraction of supporting scenarios in which the corresponding predictions appear in that orientation, and the ground-truth label indicates whether the same order holds in reality.
For each evaluated candidate $i$, let $\hat{p}_i$ denote its predicted probability and $y_i\in\{0,1\}$ its ground-truth label.
The Brier score is defined as
\begin{equation*}
    \mathrm{Brier}
    =
    \frac{1}{N}
    \sum_{i=1}^{N}
    (\hat{p}_i-y_i)^2,
\end{equation*}
where $N$ is the number of evaluated candidates. Lower scores indicate better probabilistic predictions. We report $\mathrm{Brier}_{\mathrm{int}}$ and $\mathrm{Brier}_{\mathrm{ord}}$ separately for interaction occurrence and ordering.

\subsubsection{Experimental Results and Discussion (Q5)}
\textsc{InteractDiff++} reuses the trained \textsc{InteractDiff} checkpoints without retraining. We report the original unconstrained greedy forecast \textsc{InteractDiff} as the single-path reference and evaluate the new inference procedure. In the experiments, we use the path budget $\Xi=10$, and $R=100$ joint mobility scenarios are sampled.

\begin{figure}[t]
    \centering
    \includegraphics[width=1\columnwidth]{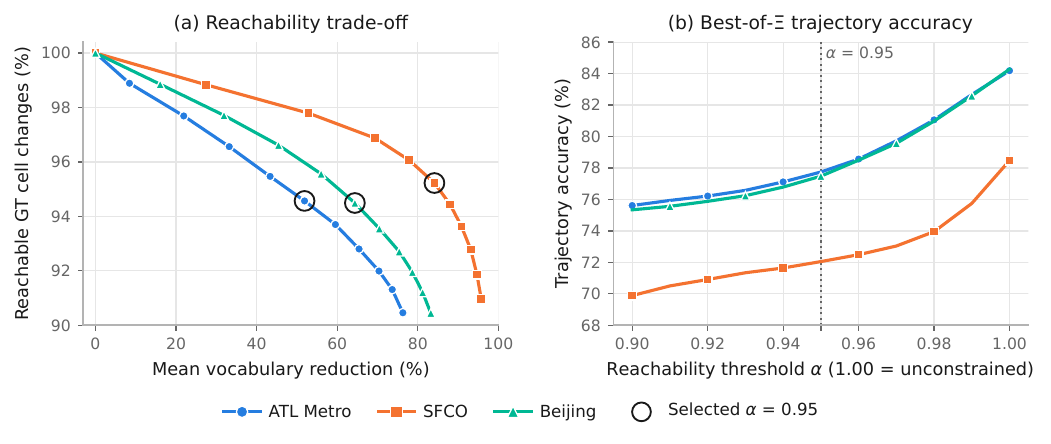}
    \caption{Empirical analysis of the reachability threshold $\alpha$ on three synthetic datasets. (a) Trade-off between spatial vocabulary reduction and the proportion of ground-truth cell-changing transitions that remain reachable. (b) Best-of-$\Xi$ trajectory accuracy (TrajAcc@10) under different $\alpha$ values. $\alpha=1.0$ corresponds to unconstrained decoding, and circles and the vertical dashed line indicate the selected $\alpha=0.95$.}
    \label{fig:alpha_analysis}
    \vspace{-5pt}
\end{figure}

\smallskip\noindent\textbf{Reachability Constraint.}
For each dataset, we set the movement threshold to the empirical $\alpha$-quantile of Euclidean displacements between consecutive five-minute observations with a cell change, estimated using only seen agents on training days. A destination cell is considered reachable if its minimum geometric distance from the preceding cell does not exceed this threshold. During decoding, logits are computed and normalized over reachable cells and the end-of-sequence token.
Figure~\ref{fig:alpha_analysis}(a) illustrates the trade-off between spatial vocabulary reduction and ground-truth transition reachability. Stricter constraints reduce the candidate vocabulary but
exclude more observed transitions. Figure~\ref{fig:alpha_analysis}(b) further shows that TrajAcc@10 increases as $\alpha$ approaches 1.0, indicating that stricter constraints can exclude correct future paths. At $\alpha=0.95$, the reachable vocabulary is reduced by 51.9\%, 84.1\%, and 64.4\% in ATL Metro, SFCO, and Beijing, respectively, while retaining 94.1--95.8\% of observed cell-changing transitions. Compared with unconstrained decoding, TrajAcc@10 decreases by approximately 6.4--6.8\%. We therefore select $\alpha=0.95$ as a practical trade-off between reducing the candidate search space, preserving most observed mobility transitions, and limiting the loss in trajectory coverage.

\smallskip\noindent\textbf{Multi-Path Mobility and Interaction Coverage.}
Table~\ref{tab:InteractDiff++_result} reports multi-path trajectory and interaction coverage on the three synthetic datasets. TrajAcc@10 is 0.3--0.7\% lower than the greedy \textsc{InteractDiff} forecast. This decrease stems from the reachability constraint: at $\alpha = 0.95$, 4.2--5.9\% of observed cell transitions fall outside the reachable set, so some correct paths cannot be retained. Without the constraint, TrajAcc@10 increases by 6.4--6.8\% and exceeds the greedy forecast (Figure~\ref{fig:alpha_analysis}b). The constraint therefore trades a small loss in trajectory coverage for a 51.9--84.1\% smaller candidate vocabulary. This indicates that reachability-constrained multi-path decoding is able to retain comparable trajectory coverage while providing alternative future paths.

\begin{table*}[thb]
\centering
\caption{Multi-path trajectory and interaction coverage of \textsc{InteractDiff++} on three synthetic datasets. TrajAcc@10 measures exact trajectory coverage over at most 10 retained paths per agent, with the original greedy \textsc{InteractDiff} forecast as a reference. IntCov@100 measures ground-truth interaction coverage at individual time steps, while OrderCov@100 measures the proportion of ground-truth interaction pairs jointly matched in at least one of 100 sampled scenarios.}
\label{tab:InteractDiff++_result}
\setlength{\tabcolsep}{6pt}
\begin{tabular*}{\textwidth}{@{\extracolsep{\fill}}lcccccc}
\toprule
\multirow{2}{*}{\textbf{Dataset}}
& \multicolumn{2}{c}{\textbf{TrajAcc}}
& \multicolumn{2}{c}{\textbf{IntCov}}
& \multicolumn{2}{c}{\textbf{OrderCov}} \\
\cmidrule(lr){2-3}\cmidrule(lr){4-5}\cmidrule(lr){6-7}
& \textbf{\textsc{InteractDiff}} & \textbf{@10} & \textbf{\textsc{Strong}} & \textbf{\textsc{Weak}} & \textbf{\textsc{Strong}} & \textbf{\textsc{Weak}} \\
\midrule
ATL Metro & $0.760\pm0.002$ & $0.757\pm0.001$ & $0.919\pm0.000$ & $0.921\pm0.001$ & $0.675\pm0.001$ & $0.686\pm0.001$ \\
SFCO & $0.714\pm0.001$ & $0.709\pm0.001$ & $0.868\pm0.001$ & $0.886\pm0.000$ & $0.517\pm0.001$ & $0.623\pm0.001$ \\
Beijing & $0.757\pm0.002$ & $0.750\pm0.002$ & $0.919\pm0.001$ & $0.916\pm0.000$ & $0.641\pm0.001$ & $0.686\pm0.001$ \\
\bottomrule
\end{tabular*}
\end{table*}

\smallskip\noindent
For interaction prediction, IntCov@100 reaches 86.8--92.1\% across datasets and interaction types, indicating that sampled scenarios recover a substantial proportion of ground-truth interaction observations. 
%
In contrast, OrderCov@100 is substantially lower, ranging from 51.7\% to 68.6\%. Because each scenario samples the agents' paths independently, recovering two interactions within the same scenario requires correct paths for up to four agents at once, which is considerably harder than recovering either interaction alone. 
These findings highlight the potential of multi-path inference for representing alternative interaction outcomes, while revealing the remaining challenge of recovering jointly occurring interactions needed for ordering prediction.

\smallskip\noindent\textbf{Probabilistic Interaction Occurrence and Order.}
Table~\ref{tab:InteractDiff++_Brier} reports Brier scores for interaction occurrence and ordering.  Occurrence Brier scores ($\mathrm{Brier}_{\mathrm{int}}$) range from 0.0421 to 0.0490 for \textsc{strong} interactions and from 0.0972 to 0.1269 for \textsc{weak} interactions. Because Brier scores depend on the proportion of positive candidates, the higher values for \textsc{weak} interactions partly reflect their different candidate sets. 
Ordering Brier scores ($\mathrm{Brier}_{\mathrm{ord}}$) range from 0.0178 to 0.0367, far below the 0.25 of an uninformative predictor, indicating that when two interactions are recovered together, \textsc{InteractDiff++} assigns reliable probabilities to their relative order. However, these scores are computed only on ground-truth pairs jointly recovered in at least one scenario and should therefore be read together with OrderCov@100: 31.4--48.4\% of ground-truth interaction pairs receive no ordering probability.

\begin{table}[t]
\centering
\caption{Brier scores for interaction occurrence and ordering on three synthetic datasets. $\mathrm{Brier}_{\mathrm{int}}$ evaluates time-step interaction occurrence probabilities, while $\mathrm{Brier}_{\mathrm{ord}}$ evaluates conditional ordering probabilities for ground-truth interaction pairs jointly matched in at least one sampled scenario.}
\label{tab:InteractDiff++_Brier}

\setlength{\tabcolsep}{3pt}
\renewcommand{\arraystretch}{1.18}

\begin{tabular*}{\columnwidth}
{@{\extracolsep{\fill}}lcccc@{}}
\toprule
\multirow{2}{*}{\textbf{Dataset}}
& \multicolumn{2}{c}{\textbf{Brier$_{\mathbf{int}}$}}
& \multicolumn{2}{c}{\textbf{Brier$_{\mathbf{ord}}$}} \\
\cmidrule(lr){2-3}
\cmidrule(lr){4-5}
& \textbf{\textsc{Strong}} & \textbf{\textsc{Weak}}
& \textbf{\textsc{Strong}} & \textbf{\textsc{Weak}} \\
\midrule

ATL Metro
& $0.0421\pm0.0007$
& $0.1062\pm0.0027$
& $0.0212\pm0.0012$
& $0.0367\pm0.0016$ \\

SFCO
& $0.0490\pm0.0063$
& $0.1269\pm0.0008$
& $0.0178\pm0.0012$
& $0.0240\pm0.0011$ \\

Beijing
& $0.0467\pm0.0024$
& $0.0972\pm0.0005$
& $0.0205\pm0.0002$
& $0.0289\pm0.0004$ \\

\bottomrule
\end{tabular*}
\end{table}

\section{Related Work}
\label{sec:related}

Our work is related to four main research areas: \textit{mobility prediction}, \textit{temporal link prediction}, \textit{temporal point processes}, and \textit{diffusion models}. We review representative work in each area and discuss its connection to the \textsc{ST-IOP} problem and our proposed approach.

\subsection{Human Mobility and Trajectory Prediction}
Human mobility prediction has long focused on capturing individual movement patterns, including spatial preferences, regularity, and periodicity. Early approaches employ statistical models such as Markov chains~\cite{gambs2012next}, while learning-based methods use recurrent neural networks to model sequential mobility dependencies~\cite{liu2016predicting, feng2018deepmove,luo2021stan}. More recent studies incorporate Transformer architectures~\cite{xue2021mobtcast, nadiri2025trajlearn}, large language models for urban spatio-temporal forecasting~\cite{li2024urbangpt}, and general-purpose mobility representations~\cite{long2025universal} to improve predictive performance and generalization. 
These methods are closely related to our work because future interactions depend on future mobility patterns of agents. However, many of them formulate mobility prediction as next-location prediction and are evaluated on very sparse POIs check-in datasets, and predict long periodical patterns of individuals (for example, weekly). In contrast, our approach is not limited to POIs and predict the next $H$ time steps short-term mobility pattern. Furthermore, on top of trajectory forecasting,  we evaluate whether predicted trajectories recover future interactions among multiple agents, and whether the temporal order of those interactions is preserved. Our task treats trajectory prediction as an intermediate step toward ordered spatio-temporal interaction forecasting. Furthermore, we consider multiple plausible mobility futures to assess uncertainty in the resulting interactions and their ordering.

\smallskip\noindent
Probabilistic trajectory forecasting further addresses the inherent uncertainty of future mobility by modeling multiple plausible trajectories. For example, \textsc{Trajectron++}~\cite{salzmann2020trajectron++} employs probabilistic multi-agent trajectory forecasting, while \textsc{MotionDiffuser}~\cite{jiang2023motiondiffuser} uses diffusion models to capture joint distributions of future agent movements. These approaches, primarily developed for computer vision applications, demonstrate the importance of modeling uncertainty and dependencies among agents. In contrast, our probabilistic extension focuses on the interactions induced by alternative mobility futures, estimating interaction-occurrence and conditional ordering probabilities through multi-path forecasting and scenario sampling.

\subsection{Temporal Link Prediction}
Temporal link prediction aims to predict future or missing edges in evolving graphs. In mobility settings, agents can be represented as nodes, while their interactions form time-dependent edges. Neural temporal graph models learn dynamic time-dependent node representations from historical edges, including \textsc{DyRep}~\cite{trivedi2019dyrep}, \textsc{TGAT}~\cite{xu2020inductive}, \textsc{TGN}~\cite{rossi2020temporal}, \textsc{EvolveGCN}~\cite{pareja2020evolvegcn}, and \textsc{DyGFormer}~\cite{yu2023towards}. Memory-based approaches such as \textsc{EdgeBank}~\cite{poursafaei2022towards} provide strong non-parametric alternatives by exploiting previously observed edges.
Temporal link prediction is a natural baseline for our problem because future interactions can be represented as temporal edges between agents. However, standard temporal graph methods primarily estimate the occurrence of candidate edges, often under a negative-sampling evaluation protocol. They do not explicitly generate the future locations that give rise to the interaction. As a result, additional design choices are needed to adapt them to our setting, including how to construct future link candidates in inference time and how to recover an ordered interaction sequence. Our approach instead derives interactions from predicted trajectories, enforcing spatio-temporal consistency through the mobility representation.

\subsection{Temporal Point Process and Event Sequence}
Temporal point processes provide a probabilistic framework for modeling events in continuous time. Classical Hawkes processes capture self-exciting event dynamics~\cite{hawkes1971spectra}, while neural temporal point processes employ recurrent networks, attention mechanisms, and Transformers to model event occurrences and inter-event times~\cite{mei2017neural, zuo2020transformer,zhang2020self}. Recent studies further investigate expressive models for marked and spatio-temporal event sequences~\cite{yuan2023spatio, panos2024decomposable, yu2025eventformer}.
These approaches are relevant because mobility transitions and interactions can both be represented as temporal events. However, ST-IOP additionally requires predicting spatially grounded mobility sequences and identifying interactions that emerge from the temporal overlap of multiple agents' trajectories. Directly applying temporal point processes to our setting is nontrivial. Therefore, while our primary focus is discussing these methods conceptually, to examine the applicability of event-sequence modeling to this setting, we adapt the Transformer Hawkes Process (\textsc{THP})~\cite{zuo2020transformer} and the spatio-temporal diffusion point process (\textsc{DSTPP}) of Yuan et al.~\cite{yuan2023spatio} as trajectory forecasting baselines.

\subsection{Diffusion Models}
Diffusion models have emerged as a powerful framework in a number of domains. In computer vision trajectory-related tasks, denoising objectives are used to generate pedestrian and vehicle trajectories with environmental or interaction-aware conditioning~\cite{gu2022stochastic, jiang2023motiondiffuser}. In spatio-temporal analysis, they are used to forecast aggregated signals such as traffic states and graph-structured time series~\cite{ruhling2023dyffusion, wen2023diffstg, zheng2023diffuflow}.  These methods target continuous or aggregated data, which are not directly applicable to our setting.
Several studies have explored diffusion models for individual-level trajectory data, where trajectories are represented as sequences of timestamped locations. These methods address related but different tasks, including trajectory generation~\cite{zhu2023difftraj, wei2024diff,chu2023trajgdm}, trajectory imputation~\cite{tashiro2021csdi, pmlr-v267-liu25bg} and general-purpose mobility simulation~\cite{chu2023trajgdm}. More recently, \textsc{GenMove}~\cite{long2026one} introduced a general mobility modeling framework that supports multiple tasks, including trajectory generation, recovery, and prediction.
We adapt \textsc{DiffTraj}~\cite{zhu2023difftraj} and \textsc{GenMove}~\cite{long2026one} as trajectory-specific diffusion baselines in our experiments.
\section{Ethical Implications}
\label{sec:ethics}

\smallskip\noindent\textbf{Privacy and Data Protection.}
Using trajectory data raises concerns about individual privacy and the potential for re-identification of individuals. To protect the privacy of individuals, all datasets used in the experimental evaluation have been anonymized and aggregated. The original datasets are publicly available and are free of use (for research intent purposes), as outlined by their respective curators, and were deemed to be collected with proper informed consent and ethical approvals. Moreover, they have undergone the necessary preprocessing to meet specific research requirements. We also followed all terms and conditions of use as specified by the dataset providers, including properly attributing their work.

\smallskip\noindent\textbf{Other Ethical Considerations.}
Deep generative models pose challenges, such as the generation of plausible but incorrect data in certain scenarios. In designing and developing our model, we have made a conscientious effort to proactively address potential ethical considerations. We have been diligent in adopting responsible practices to the best of our knowledge and capacity. By doing so, we aim to ensure that deploying deep generative models for trajectory prediction aligns with societal values and prioritizes the well-being of individuals and communities.

\smallskip\noindent\textbf{Fairness and Biases in Trajectory Datasets.} We recognize that existing trajectory datasets often contain inherent biases and may not comprehensively represent all demographic or geographic segments, and such biases can potentially lead to unequal performance across different groups. While addressing these issues is critical for developing equitable and reliable trajectory prediction systems, a detailed investigation into dataset biases is beyond the scope of this paper. We encourage future research to perform comprehensive bias assessments on publicly available trajectory datasets.

\section{Conclusion}
\label{sec:conclusion}
In this paper, we studied the Spatio-Temporal Interaction Order Prediction (ST-IOP) problem, which aims to forecast future interactions among moving agents, including their participants, locations, timing, duration, and temporal order. We proposed \textsc{InteractDiff}, an event-level discrete diffusion framework that predicts future mobility through location transitions and dwell durations, from which interactions and their temporal order are derived through explicit spatio-temporal overlap. To account for multiple plausible mobility futures, we further introduced \textsc{InteractDiff++}, a probabilistic inference extension that combines reachability-constrained multi-path decoding with joint mobility scenario sampling to estimate interaction-occurrence and conditional ordering probabilities without retraining the underlying model.
Experiments on three simulated and two real-world datasets demonstrated the effectiveness of \textsc{InteractDiff} in trajectory forecasting, interaction prediction, and interaction ordering. Additional experiments examined the contributions of key model components, its sensitivity to temporal and spatial configurations, and its generalization to held-out agents. \textsc{InteractDiff++} further demonstrated the ability to represent alternative mobility futures and recover future interactions across sampled scenarios, while highlighting the challenge of jointly recovering interaction pairs required for conditional ordering estimation.

\smallskip\noindent\textbf{Future work}.
In future work, an important direction is to model dependencies between agents' future mobility choices. \textsc{InteractDiff++} currently samples each agent's path independently. Capturing such dependencies could improve the joint recovery of interactions and increase interaction-order coverage.

\smallskip\noindent\textbf{Note on Responsible Deployment}. 
It is important to note that interaction forecasting relies on sensitive mobility patterns; therefore, practical deployments should incorporate privacy protection, data aggregation, and appropriate governance safeguards.


\section*{GenAI Usage Disclosure}
Generative AI tools, including OpenAI's GPT-6~\cite{openai2026gpt6} and Anthropic's Claude Opus 5.5~\cite{claudecode}, were used to support brainstorming, language refinement, code organization, figure assistance and advanced proofreading of this manuscript. The final paper reflects the authors' original ideas, analysis, and intellectual contributions, and is not predominantly the product of the tools' generative capabilities. The authors take full responsibility for the accuracy, integrity, and originality of all material presented, and confirm compliance with the \href{https://www.acm.org/publications/policies/new-acm-policy-on-authorship}{ACM Policy on Authorship}.

\clearpage
\bibliographystyle{ACM-Reference-Format}
\bibliography{refs}


\end{document}